\documentclass[10pt,twocolumn,letterpaper]{article}

\usepackage[pagenumbers]{cvpr} 
\usepackage{multirow}
\usepackage{graphicx}
\usepackage{booktabs}
\usepackage{amsmath}
\usepackage{array}
\usepackage{booktabs}
\usepackage{multirow}
\usepackage{longtable}
\usepackage{fix-cm}

\usepackage[pass]{geometry}

\newsavebox{\introRightBox}
\newsavebox{\introLeftBox}
\newlength{\introPatchW}
\newlength{\introGap}
\newlength{\introRightW}
\usepackage{bbding}
\usepackage{setspace}
\usepackage[table]{xcolor}
\usepackage{booktabs,multirow,graphicx}
\usepackage{makecell}
\definecolor{cvprblue}{rgb}{0.21,0.49,0.74}
\usepackage[pagebackref,breaklinks,colorlinks,allcolors=cvprblue]{hyperref}

\def\confName{CVPR}
\def\confYear{2027}

\title{AGPOSR: Adaptive Generative Prior Orchestration for Image Super-Resolution}

\author{
    Junyang Chen$^{1,2}$ \quad
    Jiangxin Dong$^{1,\dagger}$ \quad
    Hao Chen$^{1,2}$ \quad
    Xindong Zhang$^{2}$ \quad
    Jinshan Pan$^{1,\dagger}$ \\
    $^{1}$Nanjing University of Science and Technology \quad
    $^{2}$OPPO Research Institute \\
    \url{https://github.com/JyChen9811/AGPOSR}
}

\begin{document}
\maketitle

\begin{abstract} 
We propose AGPOSR, an image super-resolution framework that adaptively orchestrates generative priors to meet the restoration needs of each region.
Two observations motivate our design.
Prior adaptation can yield content-specific restoration capabilities, and even regions of the same content type can benefit from different enhancement strengths.
Building on the potential of prior adaptation, we first develop content-aware prior orchestration (CAPO) with a specialize-then-orchestrate training strategy to establish and coordinate content-specific restoration capabilities within a shared backbone.
To enable region-wise strength selection, we introduce adaptive enhancement strength modulation (AESM), which provides a continuous range of enhancement strengths by interpolating between the responses of conservative and aggressive expert variants.
We further develop a negative-driven preference learning (NDPL) strategy that derives preference signals from the contrast between unfaithful restoration candidates and the ground truth to guide region-wise strength selection in AESM.
Experiments demonstrate that AGPOSR achieves favorable performance across real-world SR benchmarks, including those for text and face restoration.

\end{abstract}

\begin{figure*}[t]
    \centering
    \begingroup

    \newcommand{\introdir}{Fig/fig_intro_v6}
    \newcommand{\introfont}{\small}

    \setlength{\introPatchW}{0.135\textwidth}
    \setlength{\introGap}{0.006\textwidth}
    \setlength{\introRightW}{%
        \dimexpr 4\introPatchW + 3\introGap\relax
    }

    \setlength{\tabcolsep}{0pt}
    \renewcommand{\arraystretch}{0}

    \newcommand{\intropatch}[1]{%
        \includegraphics[width=\introPatchW]{\introdir/#1}%
    }

    \newcommand{\introdesc}[1]{%
        \parbox{\introRightW}{%
            \centering
            \introfont
            \strut #1\strut\par
        }%
    }

    \sbox{\introRightBox}{%
        \begin{tabular}{%
            @{}c@{\hspace{\introGap}}
            c@{\hspace{\introGap}}
            c@{\hspace{\introGap}}c@{}
        }
            \intropatch{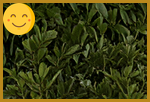}
            & \intropatch{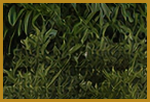}
            & \intropatch{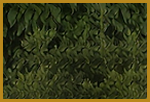}
            & \intropatch{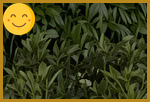}
            \\[1pt]

            \multicolumn{4}{@{}c@{}}{%
                \introdesc{%
                    (a) The general-purpose model produces more recognizable leaf shapes.
                }%
            }
            \\[3pt]

            \intropatch{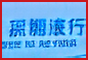}
            & \intropatch{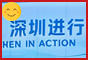}
            & \intropatch{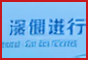}
            & \intropatch{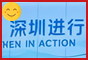}
            \\[1pt]

            \multicolumn{4}{@{}c@{}}{%
                \introdesc{%
                    (b) The conservative text-specific variant yields more legible strokes.
                }%
            }
            \\[3pt]

            \intropatch{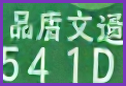}
            & \intropatch{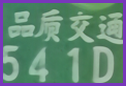}
            & \intropatch{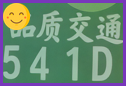}
            & \intropatch{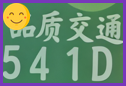}
            \\
        \end{tabular}%
    }

    \sbox{\introLeftBox}{%
        \includegraphics[
            height=\dimexpr
                \ht\introRightBox+\dp\introRightBox
            \relax
        ]{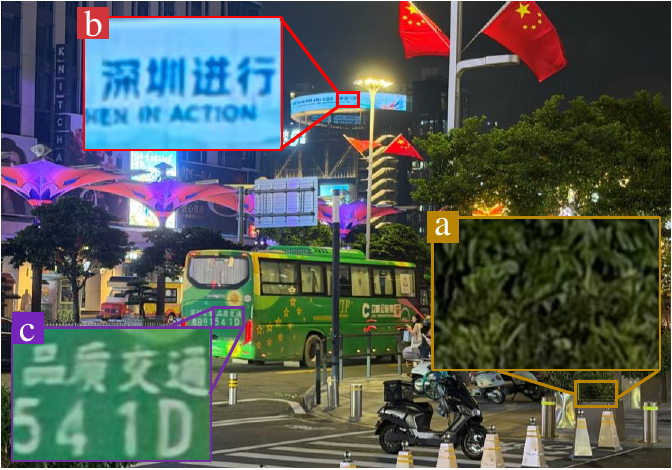}%
    }

     \resizebox*{\textwidth}{6.4cm}{%
        \begin{tabular}{@{}c@{\hspace{6pt}}c@{}}

            \parbox[c]{\wd\introLeftBox}{%
                \centering
                \introfont
                \raisebox{-2pt}[\height][\depth]{LQ Image captured with an iPhone 17 Pro}\par
            }
            &
            \begin{minipage}[c]{\introRightW}
                \centering
                \introfont
                \setlength{\tabcolsep}{0pt}
                \renewcommand{\arraystretch}{0.9}  
                \setlength{\aboverulesep}{0.6pt}   
                \setlength{\belowrulesep}{0.6pt}   
                \begin{tabular}{%
                    @{}c@{\hspace{\introGap}}
                    c@{\hspace{\introGap}}
                    c@{\hspace{\introGap}}c@{}
                }
                    \makebox[\introPatchW][c]{General SR}
                    &
                    \multicolumn{2}{@{}c@{\hspace{\introGap}}}{%
                        \makebox[
                            \dimexpr 2\introPatchW+\introGap\relax
                        ][c]{Text-specific SR}%
                    }
                    &
                    \makebox[\introPatchW][c]{%
                        \raisebox{-8pt}[0pt][0pt]{Ours}%
                    }
                    \\

                    \cmidrule(lr{2pt}){1-1}
                    \cmidrule(lr{2pt}){2-3}

                    \makebox[\introPatchW][c]{StrSR~\cite{STRSR}}
                    &
                    \makebox[\introPatchW][c]{Conservative}
                    &
                    \makebox[\introPatchW][c]{Aggressive}
                    &
                    \makebox[\introPatchW][c]{}
                    \\
                \end{tabular}
            \end{minipage}
            \\[3pt]

            \raisebox{-\height}{\usebox{\introLeftBox}}
            &
            \raisebox{-\height}{\usebox{\introRightBox}}
            \\[1pt]

            &
            \introdesc{%
                (c) The aggressive text-specific variant produces clearer strokes.
            }
            \\

        \end{tabular}%
    }

    \endgroup
    \vspace{-4mm}
\caption{%
    \textbf{Content-dependent restoration and region-dependent enhancement within a single image.}
    We compare a general-purpose SR model~\cite{STRSR}, two text-specific variants\textsuperscript{\(\ddagger\)}, and our method on three regions of the same input.
    All methods use Z-Image~\cite{zimage} as their generative backbone.
    (a) The general-purpose model produces clearer foliage than the text-specialized variants in this example.
    The text regions in (b) and (c) favor different enhancement strengths, which motivates spatially adaptive modulation within the same content category.
    Our method combines content-specific adaptation with local enhancement modulation.%
}
\label{fig: introduction}
\vspace{-7.5mm}
\end{figure*}

\section{Introduction}
Recent advances in generative image super-resolution (SR) \cite{ODTSR, STRSR, TeaSR, OMGSR} demonstrate the potential of pretrained diffusion models (\eg, FLUX~\cite{flux}, Z-Image~\cite{zimage}, and Qwen-Image~\cite{qwenimage}) to recover visually rich details from low-quality (LQ) inputs.
However, high-quality (HQ) restoration requires not only perceptual richness but also adherence to content-specific structural and semantic constraints, such as character accuracy in text and identity preservation in faces.
Meeting these diverse requirements calls for region-adaptive control over generative enhancement.

Existing studies explore both global and spatially adaptive control over generative restoration.
Several methods \cite{ODTSR,pisa-sr} regulate enhancement strength through image-level control parameters, whereas Chen et al.~\cite{CODSR} employ gradient-guided noise modulation for spatially adaptive enhancement.
However, these methods remain insufficiently tailored to the restoration needs of individual regions.
We therefore revisit how generative enhancement should be controlled across image regions.

\Cref{fig: introduction} illustrates two complementary aspects of regional restoration within a single image.
First, the general-purpose and text-specialized models exhibit different local advantages: the former produces clearer foliage in \Cref{fig: introduction}(a), whereas the latter can improve the appearance of character strokes in \Cref{fig: introduction}(b) and (c) under appropriate enhancement settings.
Second, the two text regions respond differently to the text-specialized variants.
The conservative variant better preserves character structures in \Cref{fig: introduction}(b), whereas the aggressive variant recovers clearer strokes in \Cref{fig: introduction}(c).
These qualitative observations suggest that content specialization should be complemented by local modulation of restoration behavior. They motivate us to jointly consider which content-adapted prior to use and how to adjust its contribution according to the restoration needs of individual regions.

To this end, we propose AGPOSR, an adaptive generative prior orchestration framework for image super-resolution built upon a pretrained diffusion Transformer (DiT).
Its first component, content-aware prior orchestration (CAPO), organizes content-specific LoRA experts within a shared backbone.
Guided by content masks derived from pretrained text and face detectors, CAPO routes image tokens to text, face, or general-content experts, while self-attention aggregates information across content types. 
However, reconciling content specialization with cross-region coherence is non-trivial.
Training these experts solely on content-specific data promotes specialization but can produce visible seams in mixed-content images.
Introducing mixed-content data from the outset improves cross-region coherence but can compromise content-specific restoration performance.
CAPO therefore adopts a specialize-then-orchestrate strategy: it first specializes experts using content-specific data, then coordinates them on mixed-content images to promote cross-region coherence.

Content specialization alone does not determine the appropriate local enhancement strength.
We then develop adaptive enhancement strength modulation (AESM), which equips each content-specific expert with a conservative and an aggressive variant, trained on mildly and severely degraded data, respectively.
By dynamically interpolating their feature responses, AESM approximates a continuous spectrum of enhancement strengths, ranging from conservative fidelity preservation to aggressive detail generation, without requiring a separate expert for each strength setting.

Moreover, learning this modulation requires supervision that guides appropriate strength selection for each region.
Preference optimization provides a way to learn from alternative restoration candidates, but candidates preferred at the image level may still contain local content errors.
We therefore propose negative-driven preference learning (NDPL), using the paired high-quality ground truth (GT) as the positive reference.
Restoration candidates are generated offline by varying expert-strength configurations.
A multimodal large language model (MLLM) compares these candidates with the GT and selects the least faithful candidate according to content-specific criteria, such as character structure and facial consistency.
By contrasting the prediction with the GT and the negative candidate, the preference objective complements reconstruction supervision 
and encourages the modulation to favor more faithful restoration.

\begingroup
\renewcommand{\thefootnote}{\ensuremath{\ddagger}}
\footnotetext[3]{%
    We fine-tune the conservative and aggressive variants on mildly and
    severely degraded text images, respectively. Both use an objective
    that combines the loss used in OMGSR~\cite{OMGSR} with the CDC
    loss~\cite{CDC}.}
\endgroup

Together, CAPO, AESM, and NDPL integrate content specialization, spatial modulation, and fidelity-oriented supervision in AGPOSR. The framework achieves favorable perceptual quality on real-world benchmarks. Our main contributions are summarized as follows:
\emph{(i)} We develop CAPO with a specialize-then-orchestrate strategy to establish and coordinate content-specific restoration capabilities within a shared backbone.
\emph{(ii)} We develop AESM to provide a continuous spectrum of enhancement strengths, ranging from conservative to aggressive.
\emph{(iii)} We develop NDPL to steer enhancement strength selection away from faithfulness violations toward faithful restoration.
\emph{(iv)} The proposed AGPOSR framework achieves favorable performance compared with state-of-the-art methods.

\section{Related Work}
\subsection{Diffusion-based SR}
Multi-step diffusion methods based on ControlNet~\cite{SeeSR,PASD,DiffBIR,SUPIR} synthesize rich details, but limited interaction between LQ features and noisy latents can compromise restoration fidelity.
FaithDiff~\cite{FaithDiff} aligns these representations, while DiT4SR~\cite{DiT4SR} integrates them bidirectionally.
Both improve fidelity but require costly iterative denoising.

One-step diffusion methods~\cite{OSEDiff,TSD-SR,OMGSR} reduce inference cost to a single denoising step. Within this setting, several methods control the trade-off between fidelity and detail generation.
PiSA-SR~\cite{pisa-sr} controls enhancement through image-level interpolation between two LoRA modules, while ODTSR~\cite{ODTSR} adjusts noise strength.
These image-level controls apply a common setting across regions with potentially different restoration requirements.
CODSR~\cite{CODSR} introduces spatially adaptive noise injection guided by Sobel-derived gradient maps.
However, gradient cues alone cannot adequately reveal the content-specific constraints or enhancement strength requirements of each region.
Thus, enhancement strength control remains insufficiently coupled to regional restoration needs.
AGPOSR addresses this limitation by coordinating content-specific experts and learning enhancement strength modulation.

\subsection{Preference Learning}
Preference learning is explored in image SR to guide restoration through comparisons among candidate outputs.
RankSRGAN~\cite{ranksrgan} uses metric-derived rankings to guide restoration, while recent methods~\cite{dp2osr,gdposr} construct preference pairs and reward functions using multiple image quality metrics.
DNF-SR~\cite{DNFSR} scores restoration candidates using image quality metrics and weights positive and negative updates with the resulting rewards.
However, preferences based on global quality scores may overlook local content errors, making even preferred candidates unreliable references for faithful restoration.
ASASR~\cite{ASASR} pairs GT images with hard negatives synthesized by an adversary trained to mimic structural artifacts in the outputs of other SR models.
However, these negatives offer limited insight into how enhancement strength affects local fidelity in the model's own outputs.
AGPOSR instead generates candidate restorations under different enhancement-strength configurations and uses an MLLM to select the least faithful one.
With the GT as positive reference, the resulting preference objective promotes faithful restoration by discouraging strength choices associated with local content errors.

\section{Proposed Method}
\begin{figure*}[t]
	\begin{center}
		\includegraphics[width=0.98\linewidth]{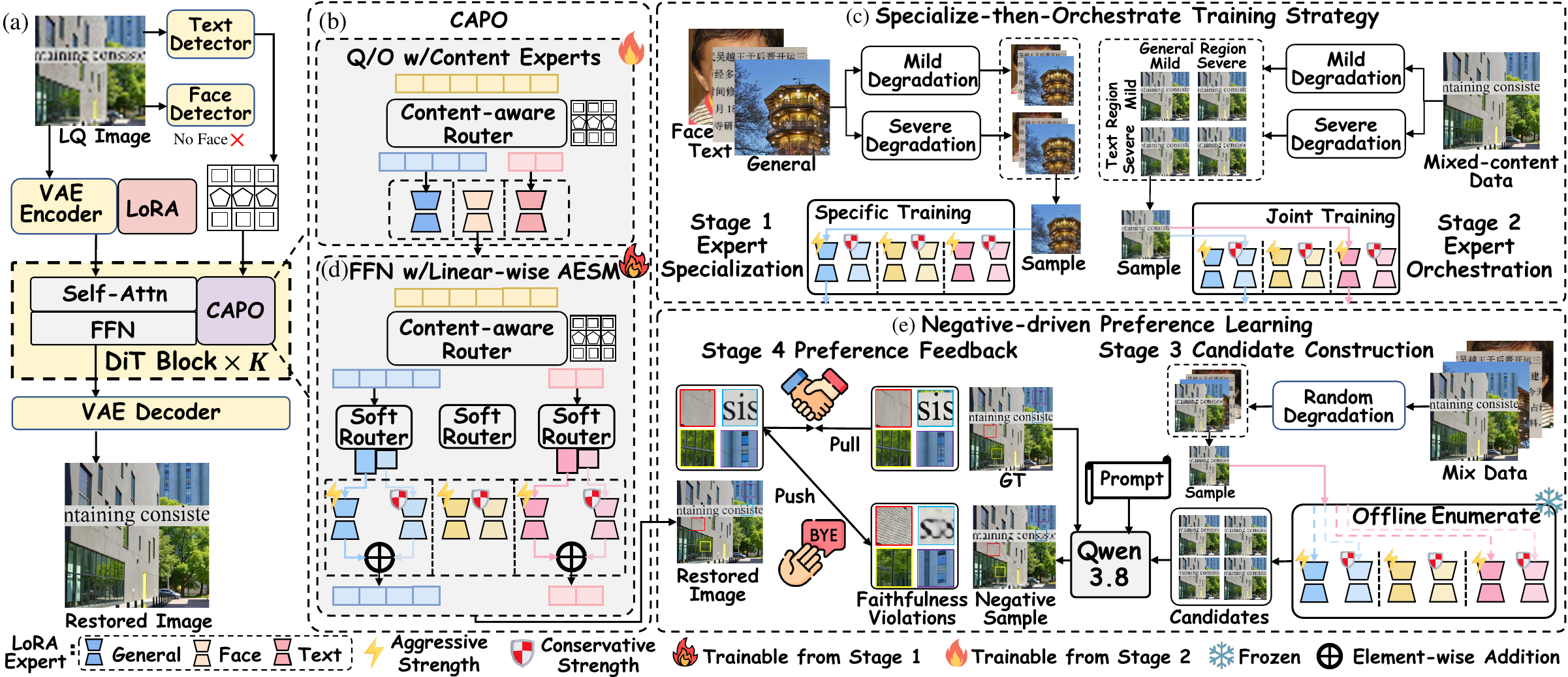}
	\end{center}
        \vspace{-6mm}
	\caption{\textbf{An overview of AGPOSR}. For content-specific restoration, a mask derived from text and face detections in the LQ image \textbf{(a)} guides the assignment of each token to its corresponding expert in content-aware prior orchestration \textbf{(b)}. We train these experts using a specialize-then-orchestrate strategy \textbf{(c)} that first establishes content-specific restoration capabilities in each expert and then coordinates them for coherent restoration across regions of mixed-content images. During specialization, one FFN expert per content type learns conservative enhancement and the other learns aggressive enhancement. For regional strength selection, adaptive enhancement strength modulation (AESM) \textbf{(d)} blends conservative and aggressive expert responses per token. Negative-driven preference learning (NDPL) \textbf{(e)} guides this blending by pairing the ground truth with the restoration an MLLM judges least faithful across strength settings.}
	\label{fig: method}
	\vspace{-7mm}
\end{figure*}

Our goal is to develop adaptive generative prior orchestration for image super-resolution (AGPOSR), a framework that adaptively orchestrates generative priors with respect to both content type and enhancement strength for faithful image restoration.
We first propose content-aware prior orchestration (CAPO), which adapts generative priors to different content types and coordinates their application across different image regions.
Building upon CAPO, we propose adaptive enhancement strength modulation (AESM), which equips each content expert with conservative and aggressive variants and dynamically combines them to enable fine-grained control over enhancement strength.
Furthermore, we introduce negative-driven preference learning (NDPL), which leverages both HQ ground truths and negative candidates to guide region-wise strength selection toward faithful restoration.
\Cref{fig: method} illustrates the overall architecture of AGPOSR. We elaborate on its key components below.

\subsection{Content-aware prior orchestration}
\label{sec: capo}

To accommodate the heterogeneous restoration needs of different content types, generative priors should be adapted to the underlying content and coordinated across image regions. Motivated by this, we develop CAPO, with its design and training strategy presented in the following three parts.

\noindent \textbf{Content-guided token assignment.}
The token-wise architecture of DiT enables content-guided token assignment, where each token is assigned to a content-specific expert, while self-attention allows information exchange across all tokens to preserve cross-region coherence.

We categorize image content into three types: text, faces, and general content, which encompasses all remaining regions. For images containing multiple content types, we employ text and face detectors to localize the corresponding regions and represent them as bounding boxes. These detections are then converted into a pixel-wise content-label map, assigning each pixel to one of the three content categories. The resulting map is downsampled and flattened to align spatially with the DiT token sequence, thereby assigning each token a content label and routing it to the corresponding expert, as illustrated in \Cref{fig: method}(a).

\noindent \textbf{Content-specific expert design.}
For each content type, we construct a dedicated expert by introducing content-specific LoRA adapters into the query and output projections, as well as all linear layers of the feed-forward network (FFN). In contrast, the key and value projections are shared across experts, enabling information exchange among different content regions through self-attention (\Cref{fig: method}(b)).

\noindent \textbf{Specialize-then-orchestrate training strategy.}
To develop content-specific restoration capabilities while ensuring compatibility among experts, we adopt a specialize-then-orchestrate training strategy (\Cref{fig: method}(c)).

In the first stage, we specialize individual experts by fine-tuning only their FFN LoRA modules on content-specific data. Specifically, a homogeneous content-label mask assigns the same content label to all tokens, thereby routing them to the corresponding expert. This stage establishes content-specific expert initialization for subsequent orchestration.
Building upon these specialized initializations, we jointly fine-tune all LoRA modules on mixed-content data to orchestrate the experts. During this stage, detector-derived content-label masks guide tokens to their respective experts. 
Meanwhile, shared self-attention facilitates information exchange across content regions, while joint optimization promotes compatibility and coordinated processing among the specialized experts.

\subsection{Adaptive enhancement strength modulation}
\label{sec: aesm}
While CAPO establishes content-specific restoration capabilities, substantial variations in restoration requirements may still exist among regions belonging to the same content category, calling for adaptive control over enhancement strength.
To address this, we introduce AESM, which derives conservative and aggressive variants of each content expert and adaptively interpolates their feature representations to enable flexible enhancement-strength control.

\noindent \textbf{Strength-specific expert variants.}
We observe that LoRA adaptation of the same backbone to LQ images with different degradation levels can produce distinct enhancement strengths.
However, directly selecting among experts trained at predefined strength levels provides only discrete control and incurs additional parameter and training costs.
To enable continuous strength adaptation without introducing multiple independently trained experts, we expand each content-specific FFN expert in CAPO into two variants: a conservative expert $E_c$ and an aggressive expert $E_a$, which serve as the endpoints of feature interpolation.
Both variants follow the specialize-then-orchestrate training strategy (\Cref{sec: capo}), with $E_c$ trained on mildly degraded data and $E_a$ on severely degraded data in both stages (\Cref{fig: method}(c)). We tailor degradation configurations to each content type and provide detailed settings in the supplementary material.

\noindent \textbf{Token-wise response modulation.}
To allow enhancement strength to vary even across regions of the same content type, we introduce a learnable router $R(\cdot)$, implemented as a linear layer, that predicts a pair of mixing weights for each token (\Cref{fig: method}(d)).
The resulting weights are used to adaptively combine the conservative and aggressive expert responses, as formulated below:
\begingroup
\setlength{\abovedisplayskip}{4pt}
\setlength{\abovedisplayshortskip}{4pt}
\setlength{\belowdisplayskip}{4pt}
\setlength{\belowdisplayshortskip}{4pt}
\begin{equation}
    \begin{split}
        &\alpha = \text{Softmax}(R(X)),
        \quad \alpha \in \mathbb{R}^{T \times 2}, \\
        &[\alpha_c, \alpha_a] = \text{Split}(\alpha),
        \quad \alpha_c, \alpha_a \in \mathbb{R}^{T \times 1}, \\
        &Y = \alpha_c \odot E_c(X) + \alpha_a \odot E_a(X),
    \end{split}
\end{equation}
\endgroup
where $X, Y \in \mathbb{R}^{T \times C}$ denote the input and output token features, respectively, with $T$ and $C$ representing the number of tokens and feature channels.
$\text{Softmax}(\cdot)$ normalizes the two expert weights independently for each token, while $\text{Split}(\cdot)$ separates $\alpha$ along its last dimension into $\alpha_c$ and $\alpha_a$, corresponding to conservative expert $E_c$ and aggressive expert $E_a$, respectively.
The operator $\odot$ denotes element-wise multiplication, with token-wise weights broadcast across feature channels.
After the two stages of strength-specific training, we jointly optimize
the router and both experts for token-wise strength modulation.
By adaptively combining the two expert responses at the token level, this design enables fine-grained control over enhancement strength.

\subsection{Negative-driven preference learning}
To guide region-wise enhancement-strength selection in AESM, we introduce NDPL (\Cref{fig: method}(e)).
Image-level preferences do not necessarily guarantee local content fidelity. To address this discrepancy, we use the paired HQ ground truth as a positive reference and identify unfaithful restoration results as negative candidates.
The resulting preference objective complements reconstruction supervision by learning from restoration failures induced by alternative enhancement-strength configurations, thereby encouraging more faithful region-wise strength selection.

\begin{table*}[!ht]
\centering
\caption{Quantitative results on real-world SR benchmarks. The best and second performances are marked in {\color{red}red} and {\color{blue}blue}, respectively.}
\vspace{-3mm}
\renewcommand\arraystretch{1.08}
\normalsize 
\resizebox{\textwidth}{!}{
\begin{tabular}{l|l|ccccccccc}
\toprule
\multirow{2}{*}{Benchmarks} & \multirow{2}{*}{Metrics} & SUPIR~\cite{SUPIR} & FaithDiff~\cite{FaithDiff} & GDPO-SR~\cite{gdposr} & OMGSR~\cite{OMGSR} & CODSR~\cite{CODSR} & ODTSR~\cite{ODTSR} & TEASR~\cite{TeaSR} & StrSR~\cite{STRSR} & Ours \\
& & {\footnotesize (SDXL)} & {\footnotesize (SDXL)} & {\footnotesize (SD2.1)} & {\footnotesize (FLUX)} & {\footnotesize (SD2.1)} & {\footnotesize (Qwen-Image)} & {\footnotesize (Qwen-Image)} & {\footnotesize (Z-Image)} & {\footnotesize (Z-Image)} \\ \hline

\multirow{6}{*}{RealPhoto60~\cite{SUPIR}}
& MUSIQ~{\color{red}$\uparrow$}         & 69.52 & 71.63 & 71.91 & 71.58 & {\color{blue}72.70} & 70.31 & 70.70 & 70.64 & {\color{red}74.39} \\
& CLIPIQA+~{\color{red}$\uparrow$}      & 0.5472 & 0.5746 & 0.5783 & {\color{blue}0.6994} & 0.5997 & 0.5199 & 0.5169 & 0.5529 & {\color{red}0.7452} \\
& NIQE~{\color{red}$\downarrow$}        & {\color{red}3.1373} & 4.1578 & 3.6168 & 3.9346 & {\color{blue}3.5125} & 3.9093 & 4.0851 & 4.1624 & 4.1879 \\
& MANIQA~{\color{red}$\uparrow$}        & 0.3994 & 0.4028 & 0.4448 & {\color{blue}0.5220} & 0.4421 & 0.3901 & 0.3838 & 0.4651 & {\color{red}0.6104} \\
& MANIQA-PIPAL~{\color{red}$\uparrow$}  & 0.6115 & 0.6507 & 0.6245 & {\color{blue}0.6784} & 0.6140 & 0.6193 & 0.5906 & 0.5950 & {\color{red}0.7160} \\
& LIQE~{\color{red}$\uparrow$}          & 4.0310 & 4.0657 & 4.2886 & {\color{blue}4.6438} & 4.4092 & 3.9976 & 3.8969 & 4.0966 & {\color{red}4.8260} \\ \hline

\multirow{6}{*}{RealDeg~\cite{FaithDiff}}
& MUSIQ~{\color{red}$\uparrow$}         & 49.50 & 60.31 & 65.14 & {\color{blue}69.43} & 65.86 & 64.42 & 63.72 & 61.25 & {\color{red}72.52} \\
& CLIPIQA+~{\color{red}$\uparrow$}      & 0.3298 & 0.4448 & 0.4879 & {\color{blue}0.5478} & 0.5268 & 0.4388 & 0.4542 & 0.4407 & {\color{red}0.6417} \\
& NIQE~{\color{red}$\downarrow$}        & 3.8639 & 3.9278 & 3.6931 & {\color{red}3.2933} & 3.4311 & 3.8087 & 3.8149 & 3.7309 & {\color{blue}3.4255} \\
& MANIQA~{\color{red}$\uparrow$}        & 0.2638 & 0.3393 & 0.3980 & {\color{blue}0.4335} & 0.4042 & 0.3938 & 0.3773 & 0.3809 & {\color{red}0.4943} \\
& MANIQA-PIPAL~{\color{red}$\uparrow$}  & 0.5213 & 0.5739 & 0.5813 & {\color{blue}0.6579} & 0.5828 & 0.6072 & 0.5665 & 0.5512 & {\color{red}0.6871} \\
& LIQE~{\color{red}$\uparrow$}          & 2.2559 & 3.0275 & 3.7168 & 3.9923 & {\color{blue}3.9943} & 3.5659 & 3.3885 & 3.3372 & {\color{red}4.3802} \\ \hline

\multirow{6}{*}{HW\_Track1~\cite{HWTrack1}}
& MUSIQ~{\color{red}$\uparrow$}         & 36.48 & 42.38 & 46.96 & 47.81 & {\color{blue}49.88} & 44.21 & 47.09 & 47.10 & {\color{red}50.20} \\
& CLIPIQA+~{\color{red}$\uparrow$}      & 0.2913 & 0.4194 & 0.4511 & 0.4502 & {\color{blue}0.4954} & 0.3826 & 0.4660 & 0.4243 & {\color{red}0.5679} \\
& NIQE~{\color{red}$\downarrow$}        & 5.1183 & 4.5797 & 4.2559 & {\color{red}3.5966} & {\color{blue}3.6764} & 4.2608 & 4.3269 & 3.9601 & 3.7865 \\
& MANIQA~{\color{red}$\uparrow$}        & 0.2474 & 0.3371 & 0.3937 & 0.3821 & {\color{blue}0.4056} & 0.3615 & 0.3766 & 0.3637 & {\color{red}0.4685} \\
& MANIQA-PIPAL~{\color{red}$\uparrow$}  & 0.4494 & 0.5148 & 0.5559 & {\color{blue}0.5847} & 0.5747 & 0.5617 & 0.5336 & 0.5398 & {\color{red}0.6226} \\
& LIQE~{\color{red}$\uparrow$}          & 1.6439 & 2.4151 & 3.0794 & 2.9962 & {\color{blue}3.4082} & 2.7120 & 2.7896 & 2.8629 & {\color{red}3.5500} \\ \hline

\multirow{6}{*}{HW\_Track2~\cite{HWTrack2}}
& MUSIQ~{\color{red}$\uparrow$}         & 37.62 & 43.44 & 44.14 & {\color{red}46.06} & 45.49 & 42.88 & 45.38 & 44.30 & {\color{blue}45.96} \\
& CLIPIQA+~{\color{red}$\uparrow$}      & 0.3027 & 0.4297 & 0.4537 & 0.4571 & {\color{blue}0.4899} & 0.3855 & 0.4584 & 0.4110 & {\color{red}0.5515} \\
& NIQE~{\color{red}$\downarrow$}        & 5.1572 & 4.5375 & 4.6921 & {\color{red}3.9147} & 4.1678 & 4.3698 & 4.2962 & 4.4813 & {\color{blue}4.0485} \\
& MANIQA~{\color{red}$\uparrow$}        & 0.2782 & 0.3768 & 0.4157 & 0.4136 & {\color{blue}0.4331} & 0.3955 & 0.4016 & 0.3954 & {\color{red}0.4700} \\
& MANIQA-PIPAL~{\color{red}$\uparrow$}  & 0.4712 & 0.5383 & 0.5583 & {\color{blue}0.5901} & 0.5720 & 0.5712 & 0.5416 & 0.5500 & {\color{red}0.6136} \\
& LIQE~{\color{red}$\uparrow$}          & 1.8327 & 2.8432 & 3.2645 & 3.3647 & {\color{blue}3.6690} & 3.0163 & 3.0599 & 3.1514 & {\color{red}3.7708} \\ \hline

\multirow{6}{*}{OPPO\_Tele}
& MUSIQ~{\color{red}$\uparrow$}         & 58.44 & 67.02 & 70.07 & 68.53 & {\color{blue}71.16} & 69.05 & 69.15 & 67.42 & {\color{red}71.70} \\
& CLIPIQA+~{\color{red}$\uparrow$}      & 0.4336 & 0.5237 & 0.5625 & 0.5441 & {\color{blue}0.5857} & 0.4999 & 0.5140 & 0.5021 & {\color{red}0.6137} \\
& NIQE~{\color{red}$\downarrow$}        & 4.8109 & 4.9849 & 5.0825 & {\color{red}4.5734} & 4.7926 & 5.1667 & 4.9699 & 5.2249 & {\color{blue}4.7224} \\
& MANIQA~{\color{red}$\uparrow$}        & 0.3295 & 0.3947 & 0.4371 & 0.4402 & 0.4407 & 0.4287 & 0.4258 & {\color{blue}0.4749} & {\color{red}0.4936} \\
& MANIQA-PIPAL~{\color{red}$\uparrow$}  & 0.5592 & 0.6199 & 0.6389 & 0.6517 & {\color{blue}0.6562} & 0.6557 & 0.6226 & 0.6007 & {\color{red}0.6745} \\
& LIQE~{\color{red}$\uparrow$}          & 2.9043 & 3.6308 & 4.2372 & 4.0317 & {\color{red}4.3688} & 3.6787 & 3.7975 & 3.7919 & {\color{blue}4.3578} \\

\bottomrule
\end{tabular}}
\label{tab:real_world_comp}
\vspace{-7mm}
\end{table*}

\noindent \textbf{Offline candidate construction.}
We synthesize LQ images by randomly sampling degradation configurations across a range of severity levels, from mild to severe.
For each LQ image, we construct candidates offline by exhaustively enumerating all possible combinations of conservative and aggressive variants across the content-specific experts.

\noindent \textbf{GT-referenced negative selection.}
We provide the MLLM with the restoration candidates and their corresponding HQ ground truth images. The MLLM is instructed to compare each candidate against its GT reference and identify content-specific fidelity violations, including detail mismatches, structural distortions, and color shifts in general content, identity inconsistencies in faces, and character distortions in text.
By leveraging the MLLM's reasoning capabilities, we aggregate these assessments across content regions and select the candidate with the most severe fidelity violations as the negative sample.

\noindent \textbf{Auxiliary preference objective.}
Given the model prediction $O$, the GT positive reference $P$, and the selected negative candidate $N$, we formulate the preference objective as:
\begin{equation}
\mathcal{L}_{\mathrm{pref}}
= \log \left( 1 + \exp \left(
\| O - P \|_2 - \| O - N \|_2
\right) \right),
\end{equation}
where $\|\cdot\|_2$ is the Euclidean norm, and $\exp(\cdot)$ and $\log(\cdot)$ denote the exponential and natural logarithm functions, respectively.
Minimizing this objective encourages the prediction to be closer to the GT reference than to the rejected candidate. Complementing restoration supervision (\ie, the full training objective of OMGSR~\cite{OMGSR}, augmented with the CDC loss for text images), the preference loss, weighted by $0.01$, provides additional optimization signals that steer region-wise strength selection away from unfaithful configurations and toward more faithful restoration.

\begin{figure*}[!t]
\footnotesize
\centering
    \begin{tabular}{c c c c c c c}

          \multicolumn{3}{c}{\multirow{5}*[30.6pt]{
            \hspace{-2.5mm} \includegraphics[width=0.325\linewidth,height=0.175\linewidth]{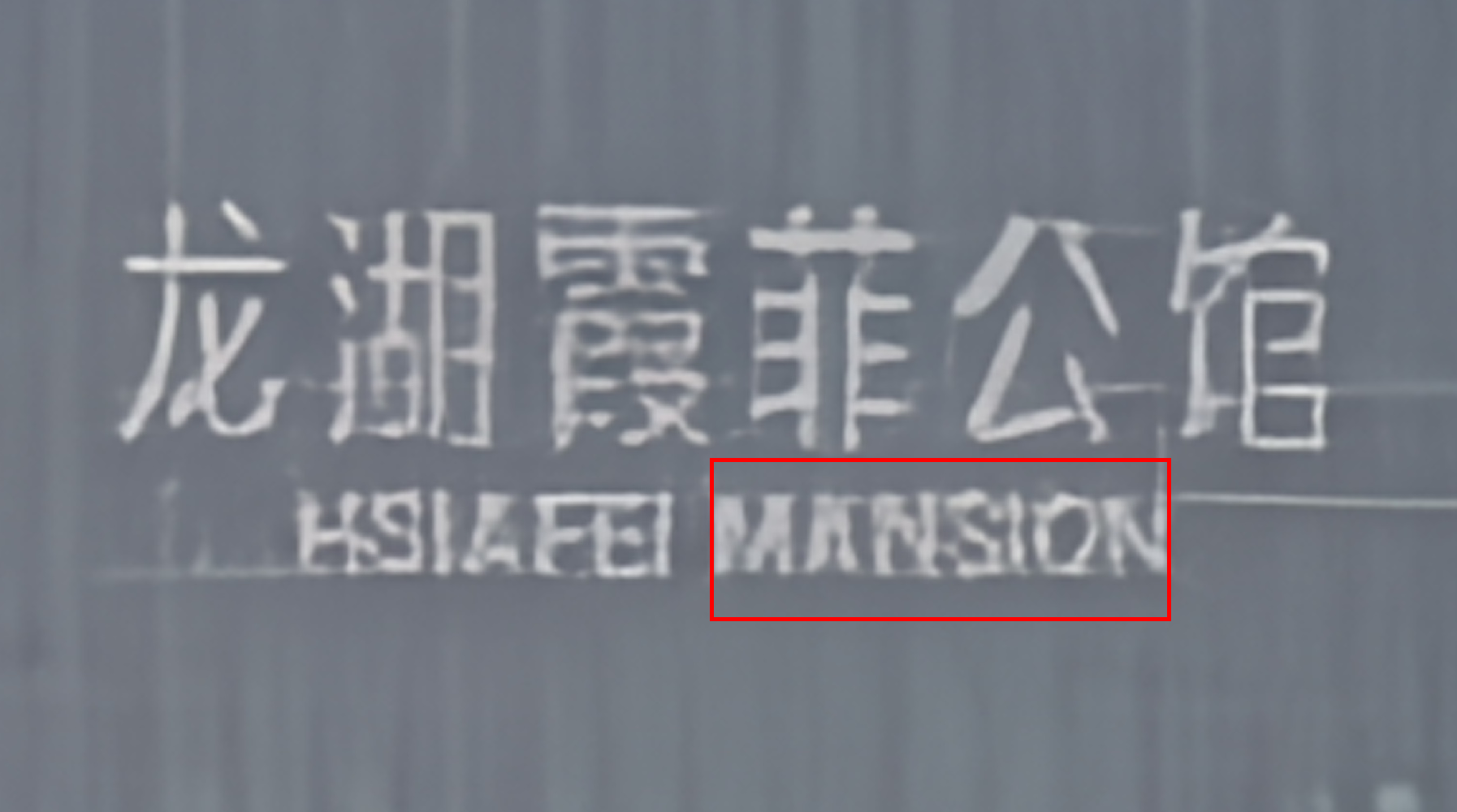}}}
            & \hspace{-4.0mm} \includegraphics[width=0.16\linewidth,height=0.075\linewidth]{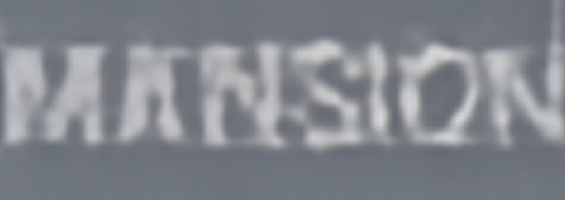}
            & \hspace{-4.0mm} \includegraphics[width=0.16\linewidth,height=0.075\linewidth]{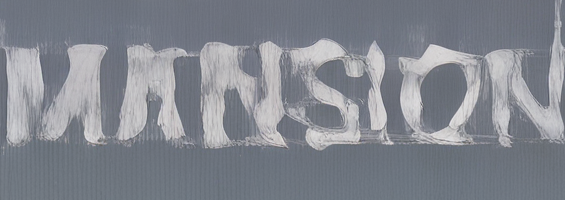} 
            & \hspace{-4.0mm} \includegraphics[width=0.16\linewidth,height=0.075\linewidth]{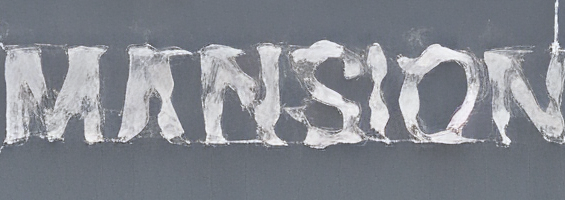} 
            & \hspace{-4.0mm} \includegraphics[width=0.16\linewidth,height=0.075\linewidth]{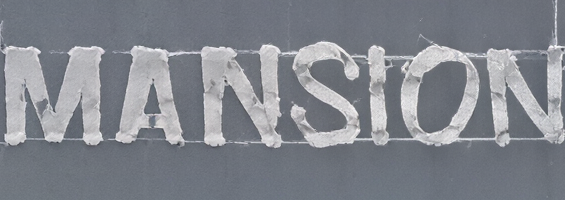} 
              \\
    		\multicolumn{3}{c}{~}                                   
            & \hspace{-4.0mm} (a) LQ patch 
            & \hspace{-4.0mm} (b) FaithDiff~\cite{FaithDiff}
            & \hspace{-4.0mm} (c) GDPO-SR~\cite{gdposr}
            & \hspace{-4.0mm} (d) OMGSR~\cite{OMGSR} \\		
    	\multicolumn{3}{c}{~} 
            & \hspace{-4.0mm} \includegraphics[width=0.16\linewidth,height=0.075\linewidth]{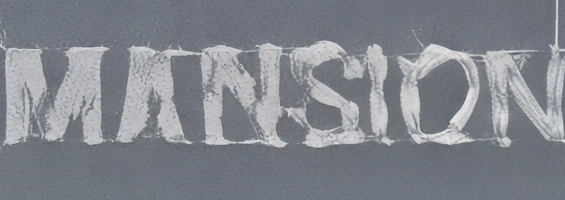} 
            & \hspace{-4.0mm} \includegraphics[width=0.16\linewidth,height=0.075\linewidth]{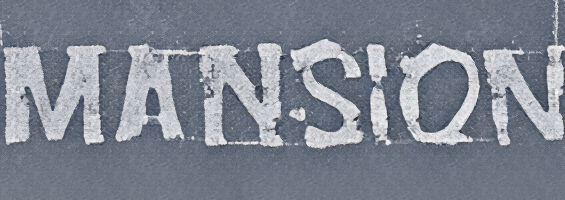} 
            & \hspace{-4.0mm} \includegraphics[width=0.16\linewidth,height=0.075\linewidth]{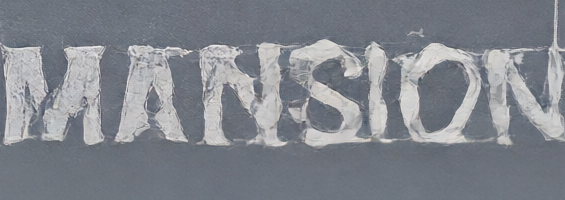} 
            & \hspace{-4.0mm} \includegraphics[width=0.16\linewidth,height=0.075\linewidth]{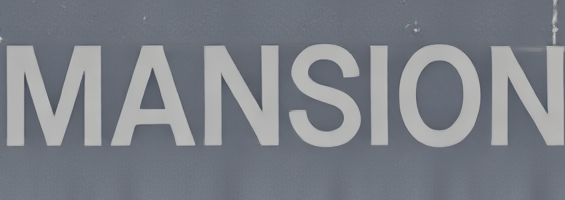} 
            \\
    	\multicolumn{3}{c}{\hspace{-4.0mm} LQ image from HW\_Track1~\cite{HWTrack1} }
            & \hspace{-4.0mm} (e) ODTSR~\cite{ODTSR}
            & \hspace{-4.0mm} (f) StrSR~\cite{STRSR}
            & \hspace{-4.0mm} (g) TEASR~\cite{TeaSR}
            & \hspace{-4.0mm} (h) Ours\\

            \multicolumn{3}{c}{\multirow{5}*[45.6pt]{
            \hspace{-2.5mm} \includegraphics[width=0.325\linewidth,height=0.235\linewidth]{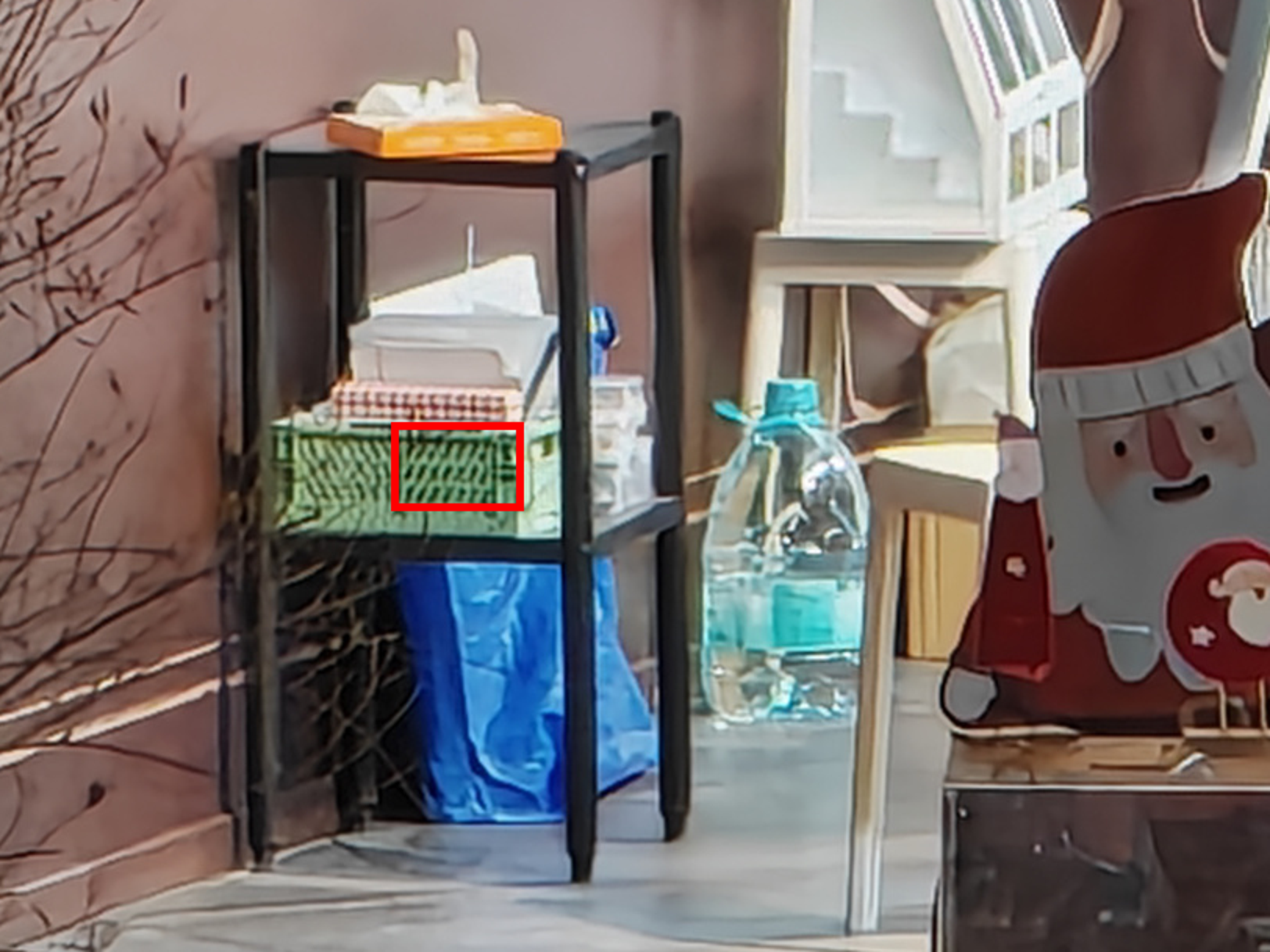}}}
            & \hspace{-4.0mm} \includegraphics[width=0.16\linewidth,height=0.105\linewidth]{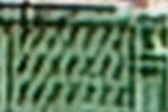}
            & \hspace{-4.0mm} \includegraphics[width=0.16\linewidth,height=0.105\linewidth]{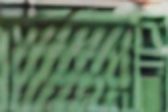} 
            & \hspace{-4.0mm} \includegraphics[width=0.16\linewidth,height=0.105\linewidth]{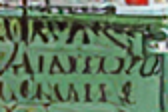} 
            & \hspace{-4.0mm} \includegraphics[width=0.16\linewidth,height=0.105\linewidth]{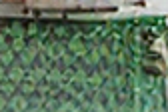} 
              \\
    		\multicolumn{3}{c}{~}                                   
            & \hspace{-4.0mm} (a) LQ patch 
            & \hspace{-4.0mm} (b) SUPIR~\cite{SUPIR}
            & \hspace{-4.0mm} (c) FaithDiff~\cite{FaithDiff}
            & \hspace{-4.0mm} (d) GDPO-SR~\cite{gdposr} \\		
    	\multicolumn{3}{c}{~} 
            & \hspace{-4.0mm} \includegraphics[width=0.16\linewidth,height=0.105\linewidth]{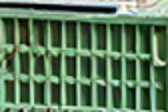} 
            & \hspace{-4.0mm} \includegraphics[width=0.16\linewidth,height=0.105\linewidth]{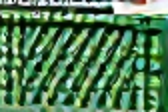} 
            & \hspace{-4.0mm} \includegraphics[width=0.16\linewidth,height=0.105\linewidth]{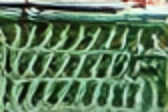} 
            & \hspace{-4.0mm} \includegraphics[width=0.16\linewidth,height=0.105\linewidth]{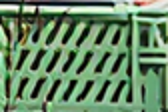} 
            \\
    	\multicolumn{3}{c}{\hspace{-4.0mm} LQ image captured by an OPPO Find X9 Ultra}
            & \hspace{-4.0mm} (e) OMGSR~\cite{OMGSR}
            & \hspace{-4.0mm} (f) StrSR~\cite{STRSR}
            & \hspace{-4.0mm} (g) TEASR~\cite{TeaSR}
            & \hspace{-4.0mm} (h) Ours \\

            \multicolumn{3}{c}{\multirow{5}*[45.6pt]{
            \hspace{-2.5mm} \includegraphics[width=0.325\linewidth,height=0.235\linewidth]{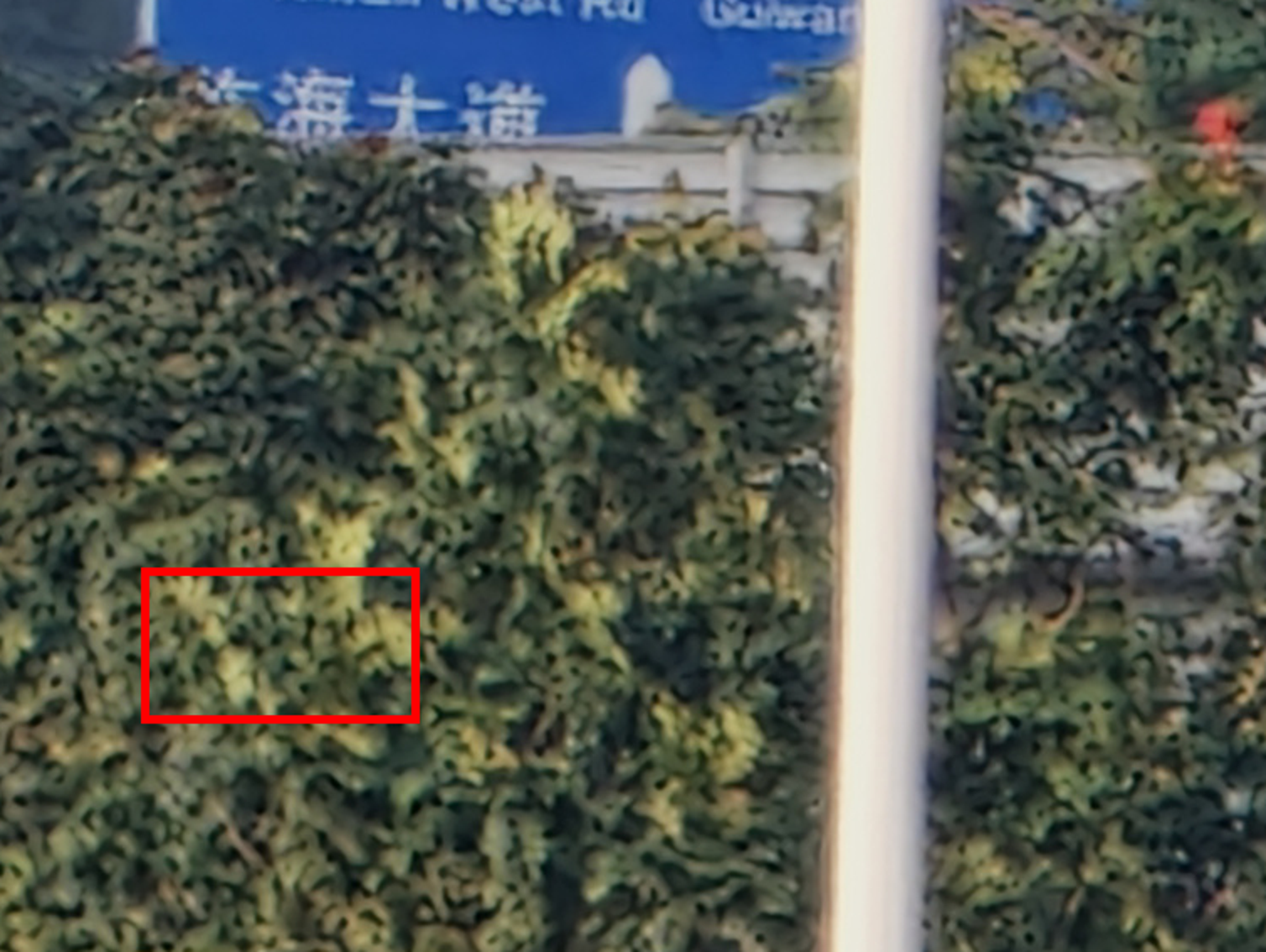}}}
            & \hspace{-4.0mm} \includegraphics[width=0.16\linewidth,height=0.105\linewidth]{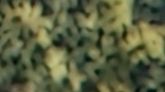}
            & \hspace{-4.0mm} \includegraphics[width=0.16\linewidth,height=0.105\linewidth]{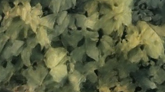} 
            & \hspace{-4.0mm} \includegraphics[width=0.16\linewidth,height=0.105\linewidth]{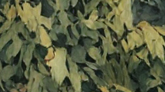} 
            & \hspace{-4.0mm} \includegraphics[width=0.16\linewidth,height=0.105\linewidth]{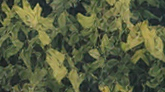} 
              \\
    		\multicolumn{3}{c}{~}                                   
            & \hspace{-4.0mm} (a) LQ patch 
            & \hspace{-4.0mm} (b) SUPIR~\cite{SUPIR}
            & \hspace{-4.0mm} (c) FaithDiff~\cite{FaithDiff}
            & \hspace{-4.0mm} (d) GDPO-SR~\cite{gdposr} \\		
    	\multicolumn{3}{c}{~} 
            & \hspace{-4.0mm} \includegraphics[width=0.16\linewidth,height=0.105\linewidth]{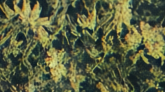} 
            & \hspace{-4.0mm} \includegraphics[width=0.16\linewidth,height=0.105\linewidth]{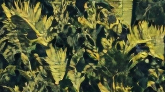} 
            & \hspace{-4.0mm} \includegraphics[width=0.16\linewidth,height=0.105\linewidth]{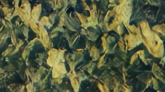} 
            & \hspace{-4.0mm} \includegraphics[width=0.16\linewidth,height=0.105\linewidth]{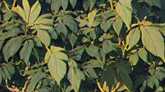} 
            \\
    	\multicolumn{3}{c}{\hspace{-4.0mm} LQ image captured by an OPPO Find X9 Ultra}
            & \hspace{-4.0mm} (e) ODTSR~\cite{ODTSR}
            & \hspace{-4.0mm} (f) StrSR~\cite{STRSR}
            & \hspace{-4.0mm} (g) TEASR~\cite{TeaSR}
            & \hspace{-4.0mm} (h) Ours\\

    \end{tabular}
\vspace{-3mm}
\caption{Image SR results on real-world benchmarks. We present samples containing multiple content types, including text, fine-scale structures, and vegetation. Without using textual prompts to guide restoration, our method restores character shapes and the basket’s diagonal slats more faithfully than competing methods while recovering realistic foliage textures.}
\label{fig: vis_real_comp}
\vspace{-6mm}
\end{figure*}

\section{Experimental Results}
\vspace{-1mm}
\label{sec: Experiment}

\subsection{Datasets and implementation details}
\noindent \textbf{Training data.} 
Our pretraining data cover three categories: general scenes, faces, and text, sourced from LSDIR~\cite{LSDIR}, NKU~\cite{DiT4SR}, FFHQ~\cite{FFHQ}, InScene~\cite{Inscence}, RCTW-17~\cite{RCTW-17}, Real-CE-train~\cite{RealCE}, and rendered Chinese or English text images.
For mixed-content data, we provide construction details in the supplementary material.
For the corresponding LQ data in the specialize-then-orchestrate stages, we use the Real-ESRGAN degradation pipeline~\cite{Real-ESRGAN} to generate mildly and severely degraded versions of each content-specific image and enumerate all combinations of these levels across content types in mixed-content images.
All images are cropped into $512\times512$ patches.

In the enhancement strength modulation stage, we select the top 20\% of the pretraining data ranked by a weighted sum of normalized MUSIQ~\cite{Musiq} and MANIQA~\cite{MANIQA} scores.
The corresponding LQ images are synthesized following the same pipeline, except that the degradation parameters are randomly sampled from mild to severe.

\noindent \textbf{Test data.} We evaluate our method on various real-world benchmarks, including the commonly used RealPhoto60~\cite{SUPIR} and RealDeg~\cite{FaithDiff} datasets, as well as two Huawei image enhancement challenge datasets hosted on Tianchi, denoted as HW\_Track1~\cite{HWTrack1} and HW\_Track2~\cite{HWTrack2}.
Both HW\_Track1 and HW\_Track2 contain $103$ test images with a resolution of $4096\times3072$.
In addition, we collect $278$ real-world telephoto images captured by the OPPO Find X9 Ultra with a resolution of $1180\times840$, denoted as OPPO\_Tele, to further evaluate the generalization of our method.
We evaluate RealPhoto60 and RealDeg at $\times 2$ and the other three datasets at their original resolution ($\times 1$).

\noindent \textbf{Implementation details.} 
The DiT and MLLM used in our method are Z-Image~\cite{zimage} and Qwen3.8-27B~\cite{qwen38}, respectively.
We remove components associated with text caption in Z-Image and perform image restoration solely based on image information.
We use PP-OCRv4~\cite{PPOCRv4} for text detection and RetinaFace~\cite{RetinaFace} for face detection.
Our method is trained on $8$ NVIDIA A800 GPUs with a batch size of $32$.
We train for $6$K, $11$K, and $3$K steps in Stages $1$, $2$, and $4$ of \Cref{fig: method}, respectively.
The LoRA rank is set to $64$ in our experiment.
We adopt the loss functions and discriminator used in OMGSR~\cite{OMGSR} for network optimization, and additionally apply CDC~\cite{CDC} loss to text training data.
The learning rates of the trainable modules in the DiT and the discriminator are set to $5\times10^{-5}$ and $1\times10^{-5}$, respectively.
The timestep and number of inference steps are set to $144$ and $1$, respectively.
%

\definecolor{lightyellow}{RGB}{255,248,220}
\definecolor{lightblue}{RGB}{240,247,255}
\begin{figure*}[!t]
\scriptsize
\centering
\begin{tabular}{@{}c@{\hspace{1mm}}c@{\hspace{1mm}}c@{\hspace{1mm}}c@{\hspace{1mm}}c@{\hspace{1mm}}c@{}}
\includegraphics[width=0.16\linewidth,height=0.1067\linewidth]{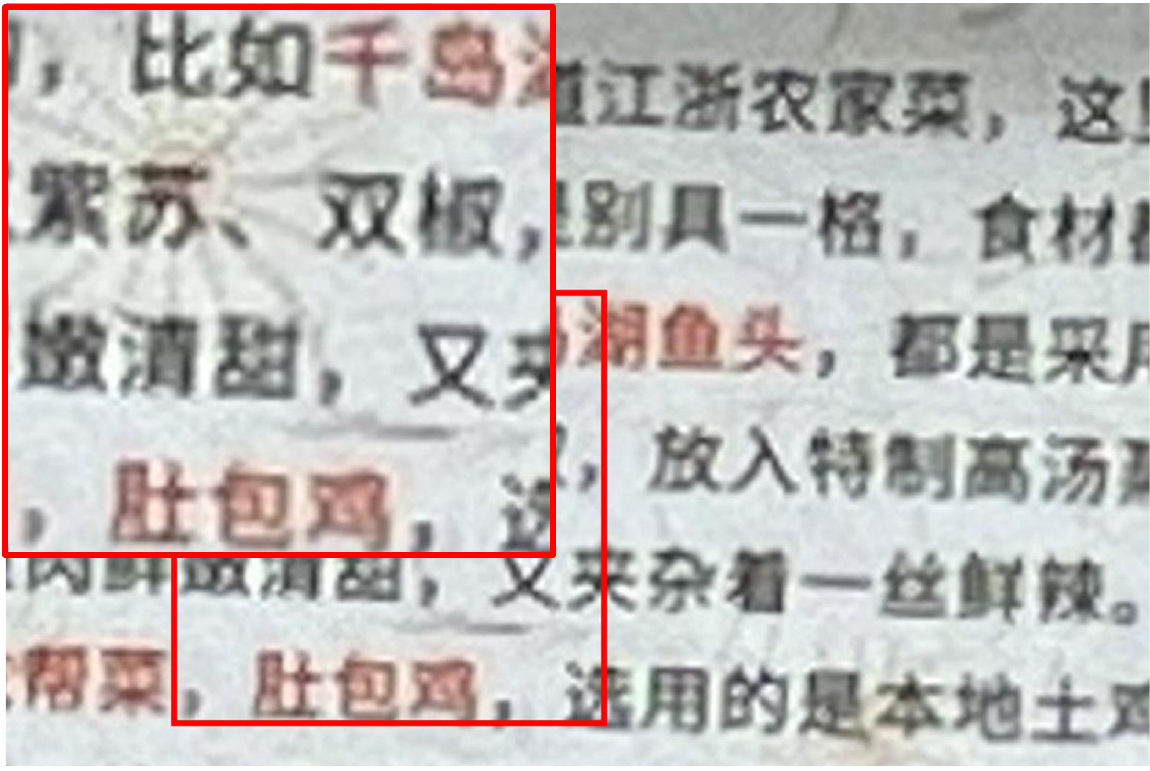} &
\includegraphics[width=0.16\linewidth,height=0.1067\linewidth]{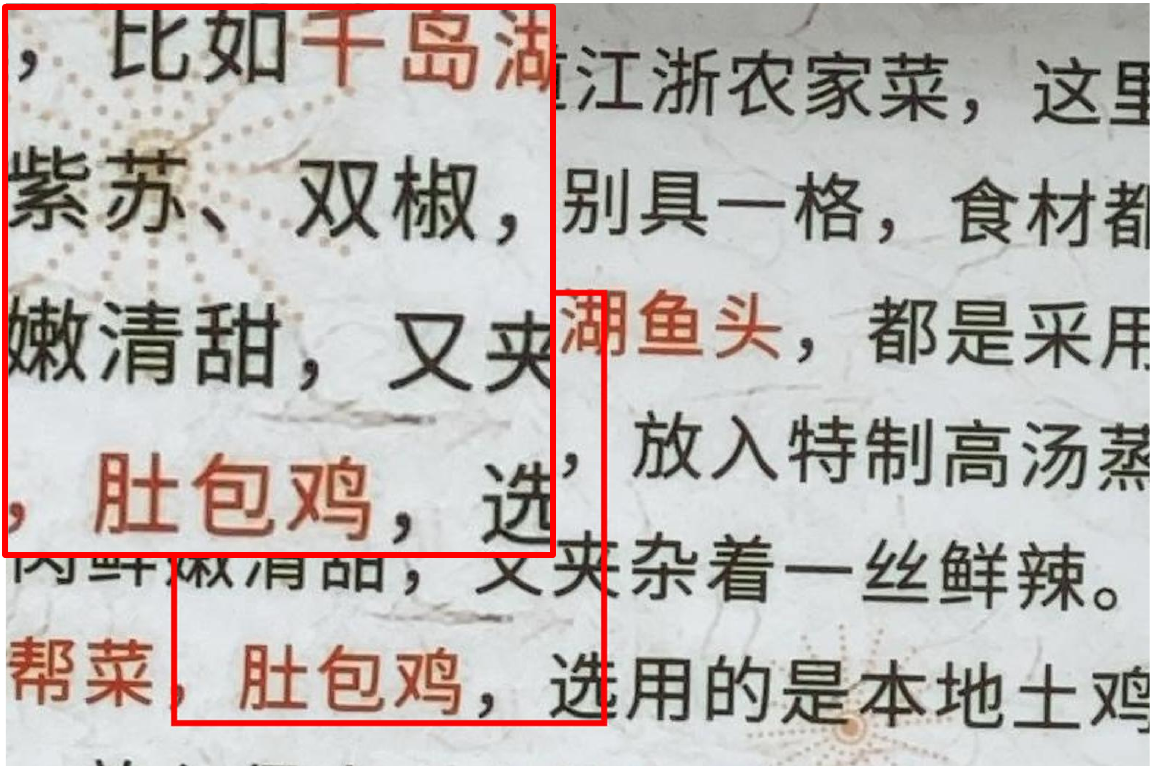} &
\includegraphics[width=0.16\linewidth,height=0.1067\linewidth]{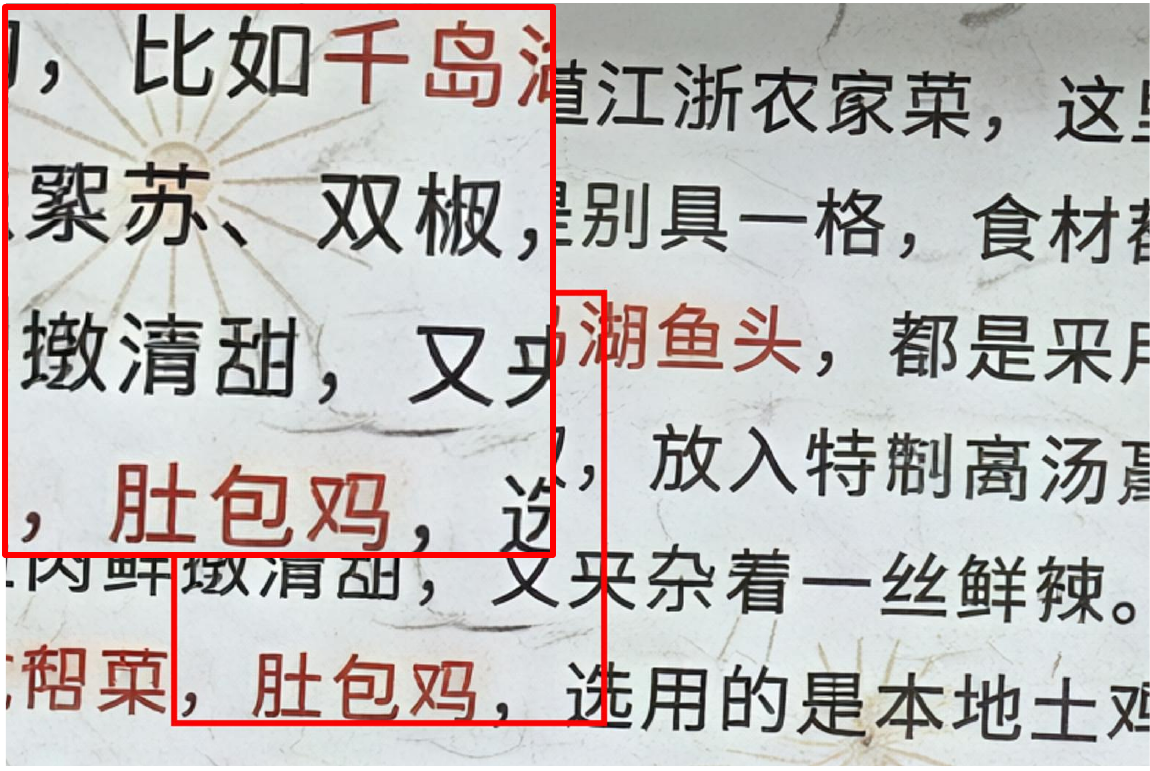} &
\includegraphics[width=0.16\linewidth,height=0.1067\linewidth]{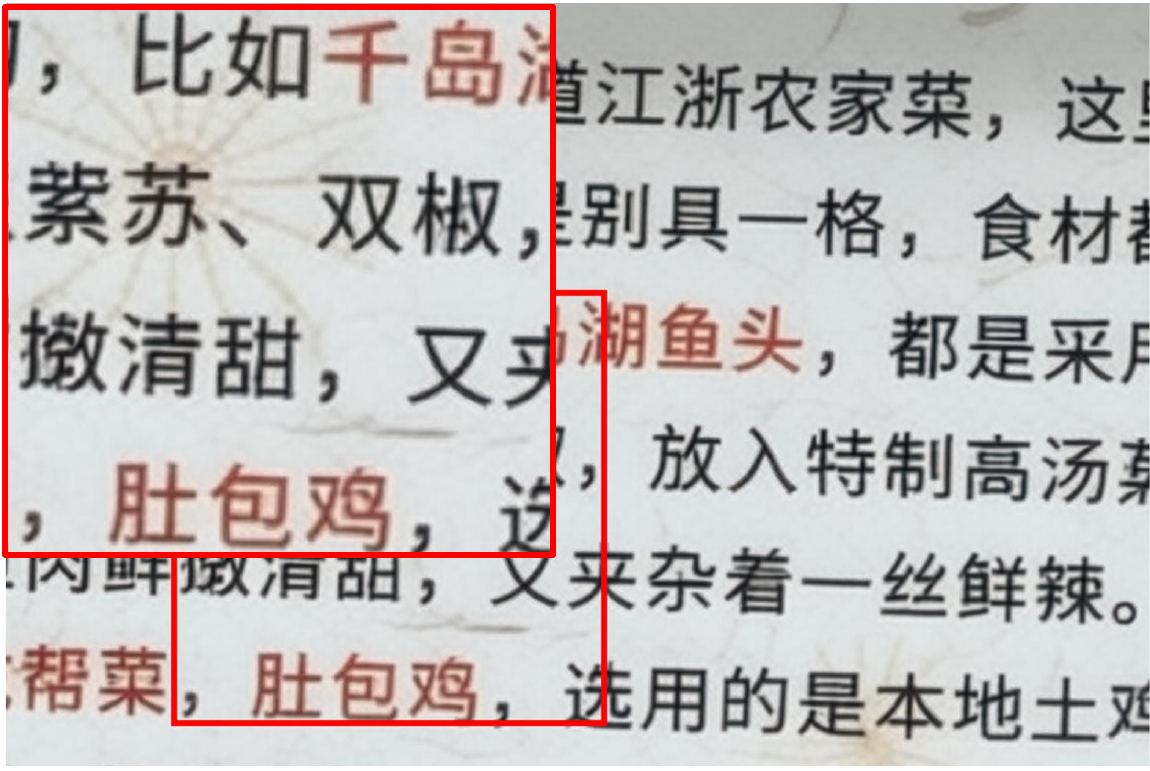} &
\includegraphics[width=0.16\linewidth,height=0.1067\linewidth]{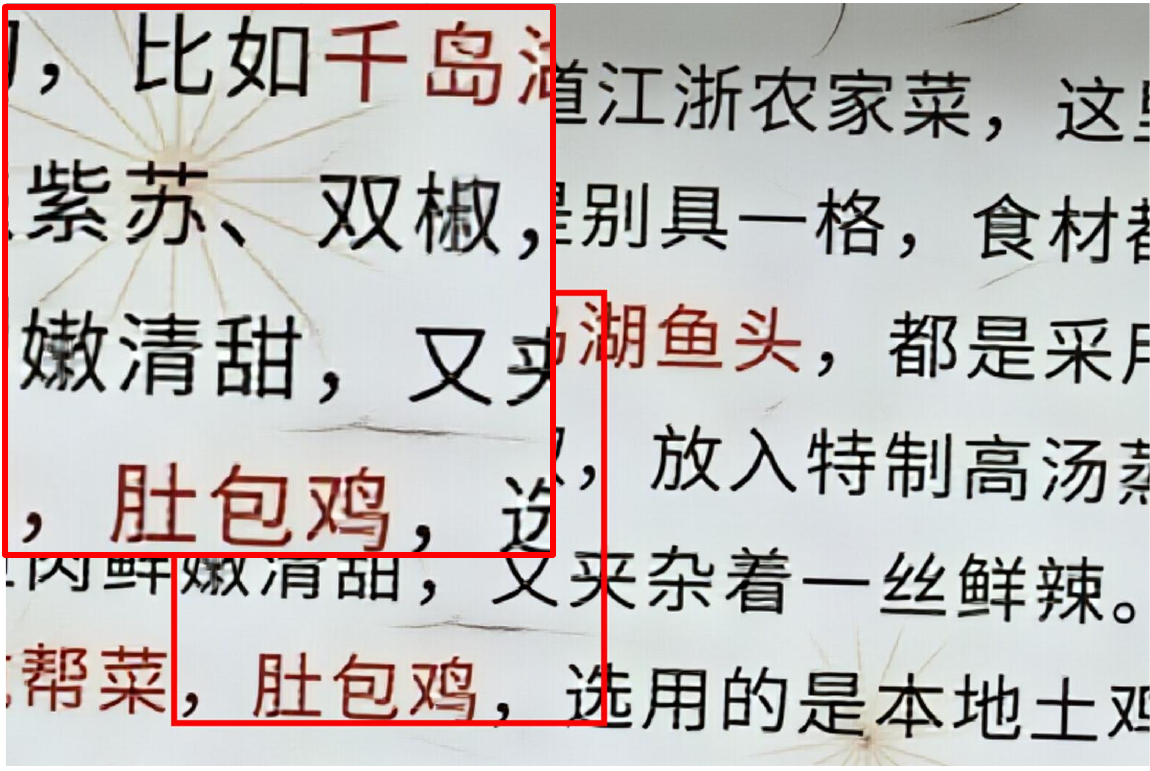} &
\includegraphics[width=0.16\linewidth,height=0.1067\linewidth]{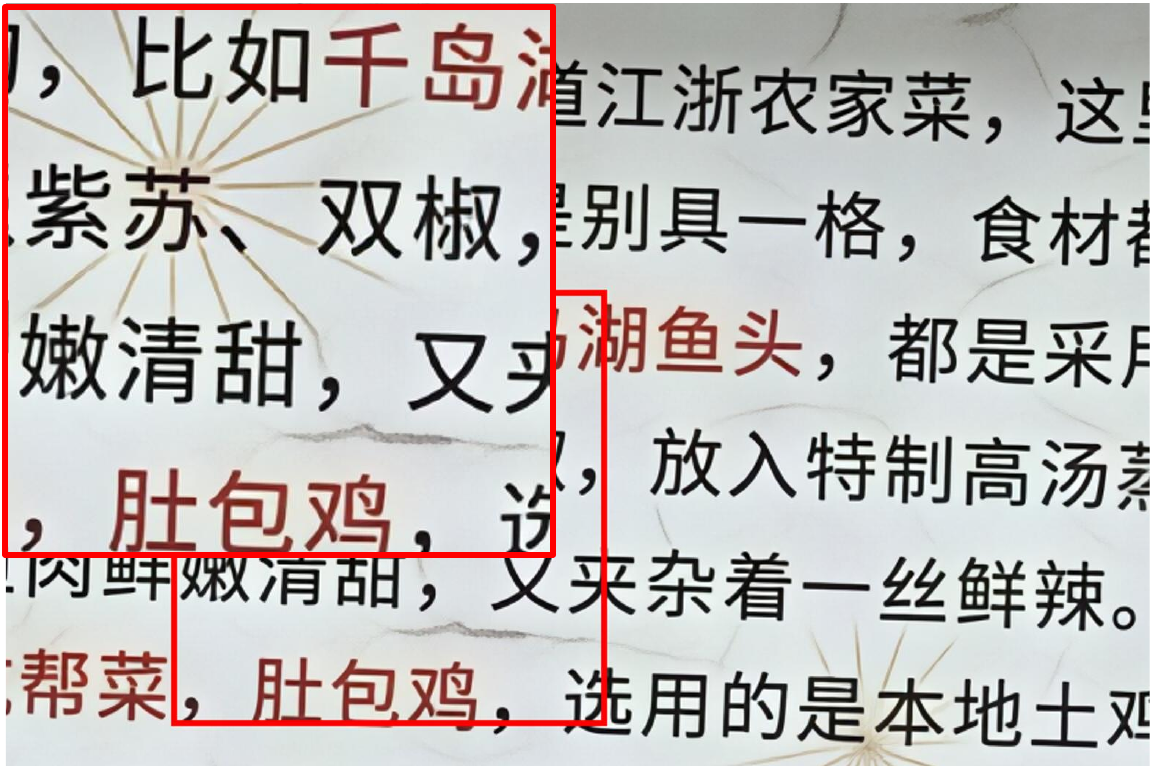} \\
(a) LQ Patch & (b) GT Patch & (c) \colorbox{lightblue}{ODTSR~\cite{ODTSR}} & (d) \colorbox{lightyellow}{TADiSR~\cite{TADiSR}} & (e) \colorbox{lightyellow}{Z-Image-Text~\cite{zimage}} & (f) Ours \\
\includegraphics[width=0.16\linewidth,height=0.1067\linewidth]{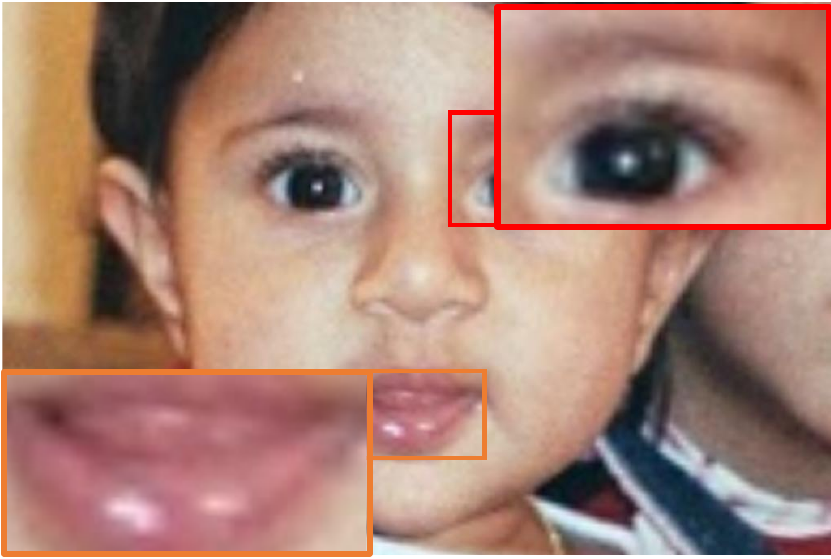} &
\includegraphics[width=0.16\linewidth,height=0.1067\linewidth]{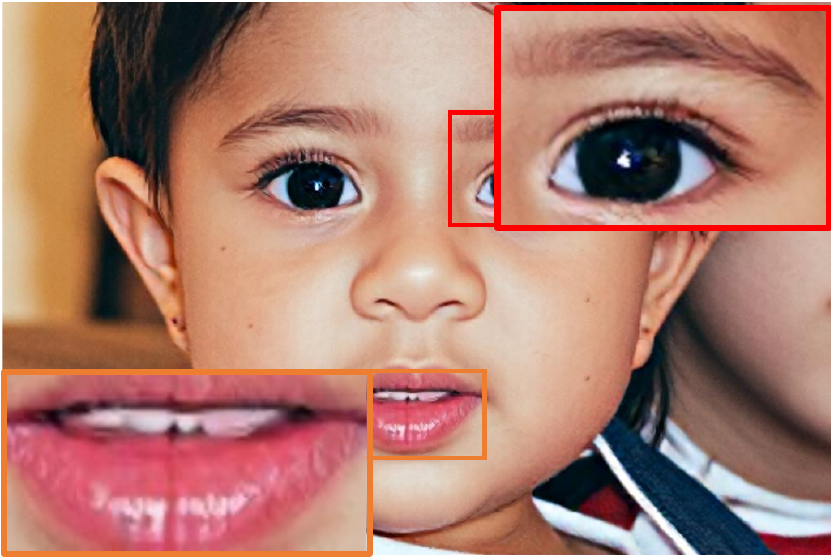} &
\includegraphics[width=0.16\linewidth,height=0.1067\linewidth]{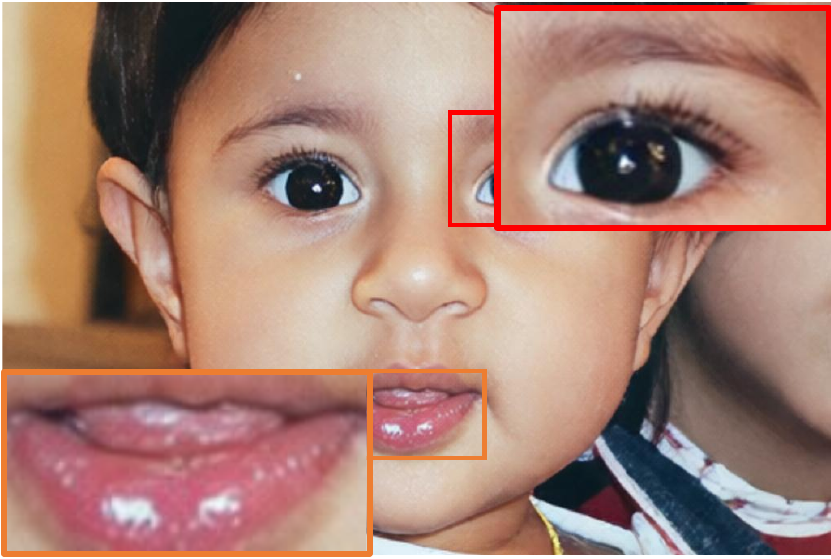} &
\includegraphics[width=0.16\linewidth,height=0.1067\linewidth]{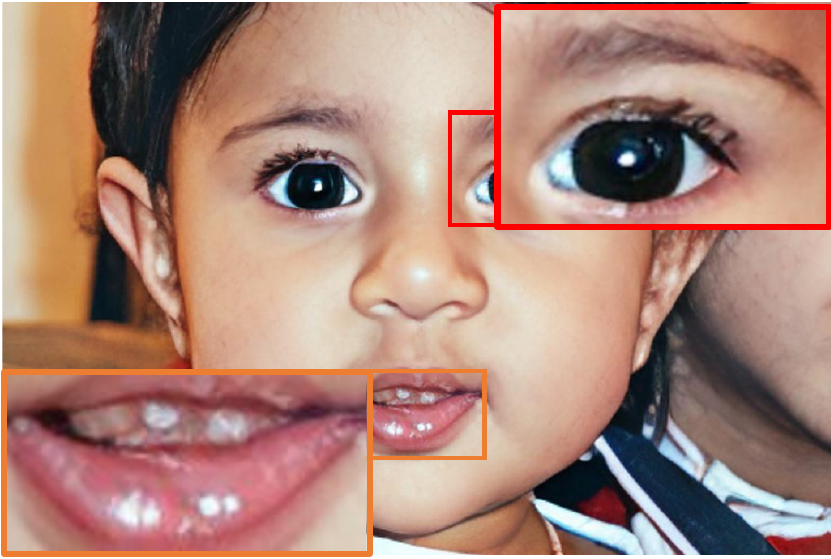} &
\includegraphics[width=0.16\linewidth,height=0.1067\linewidth]{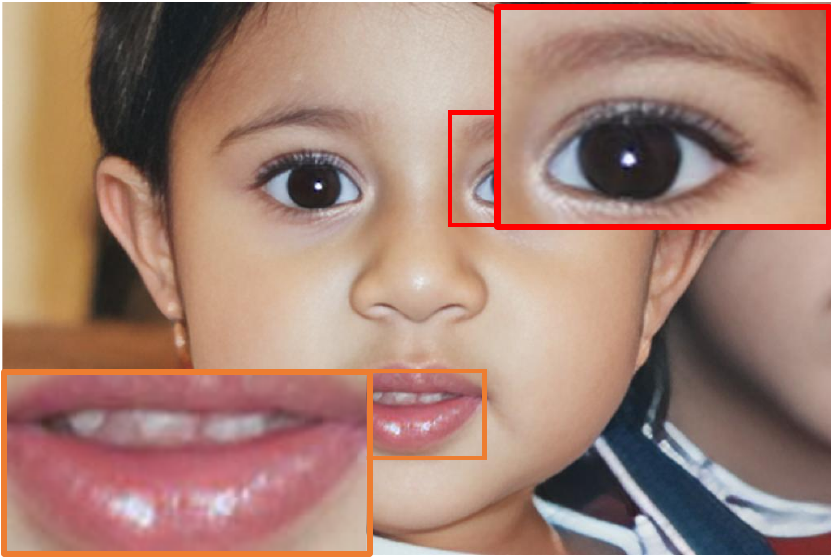} &
\includegraphics[width=0.16\linewidth,height=0.1067\linewidth]{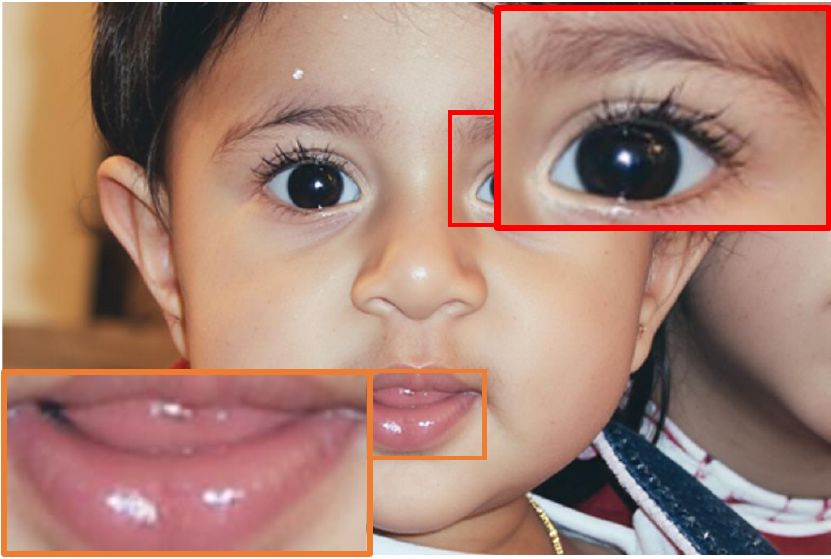} \\
(a) LQ patch & (b) \colorbox{lightblue}{StrSR~\cite{STRSR}} & (c) \colorbox{lightblue}{TEASR~\cite{TeaSR}} & (d) \colorbox{lightyellow}{OSDFace~\cite{osdface}} & (e) \colorbox{lightyellow}{CodeFormer~\cite{codeformer}} & (f) Ours \\
\end{tabular}
\vspace{-4mm}
\caption{Visual comparison on RealCE~\cite{RealCE} (top) and WebPhoto~\cite{GFPGAN} (bottom).
Our method restores clearer text and more realistic facial details.
{\setlength{\fboxsep}{1pt}\colorbox{lightblue}{\hspace{2pt}Blue shading\hspace{2pt}}} denotes general-purpose SR methods and
{\setlength{\fboxsep}{1pt}\colorbox{lightyellow}{\hspace{2pt}yellow shading\hspace{2pt}}} denotes text- or face-specific SR methods.}
\label{fig: face_comp}
\vspace{-4mm}
\end{figure*}

\definecolor{lightyellow}{RGB}{255,248,220}
\definecolor{lightblue}{RGB}{240,247,255}
\begin{table*}[t]
\centering
\begin{minipage}[t]{0.48\textwidth}
\centering
\vspace{0pt}
\caption{Quantitative comparison on Real-CE-Val~\cite{RealCE}. Text color marks the \textcolor{red}{best} and \textcolor{blue}{second-best} scores. Row shading distinguishes {\setlength{\fboxsep}{1pt}\colorbox{lightblue}{general-purpose} and \colorbox{lightyellow}{text-specific}} SR methods.}
\label{tab:text_comp}
\footnotesize
\vspace{-3mm}
\resizebox{\linewidth}{!}{%
\begin{tabular}{lccccc}
\toprule
\multirow{2}{*}{Method}
& \multicolumn{5}{c}{Real-CE-Val~\cite{RealCE} (Aligned, $\times 4$)} \\
\cmidrule(lr){2-6}
& ~~OCR-A \textcolor{red}{$\uparrow$}~~
& ~~NED \textcolor{red}{$\uparrow$}~~
& ~~ACC \textcolor{red}{$\uparrow$}~~
& ~~LPIPS \textcolor{red}{$\downarrow$}~~
& ~MANIQA \textcolor{red}{$\uparrow$}~ \\
\midrule
\rowcolor{lightblue}
ODTSR~\cite{ODTSR}
& 87.84 & 0.7845 & 0.5158 & 0.2173 & 0.3856 \\
\rowcolor{lightblue}
StrSR~\cite{STRSR}
& 87.25 & 0.7764 & 0.5126 & 0.2208 & 0.3024 \\
\rowcolor{lightblue}
TEASR~\cite{TeaSR}
& 87.77 & 0.7903 & 0.5395 & 0.2173 & 0.3297 \\
\rowcolor{lightyellow}
MARCONet~\cite{marconet}
& 86.29 & 0.7849 & 0.5286 & 0.2626 & 0.3600 \\
\rowcolor{lightyellow}
TADiSR~\cite{TADiSR}
& 90.65 & 0.8329 & 0.5994 & 0.2135 & 0.3426 \\
\rowcolor{lightyellow}
Z-Image-Text~\cite{zimage}
& \textcolor{blue}{91.84}
& \textcolor{blue}{0.8595}
& \textcolor{red}{0.6527}
& \textcolor{blue}{0.1973}
& \textcolor{blue}{0.3881} \\
\textbf{Ours}
& \textcolor{red}{92.09}
& \textcolor{red}{0.8601}
& \textcolor{blue}{0.6484}
& \textcolor{red}{0.1955}
& \textcolor{red}{0.3989} \\
\bottomrule
\end{tabular}%
}
\end{minipage}
\vspace{-2mm}
\hfill
\begin{minipage}[t]{0.475\textwidth}
\centering
\vspace{0pt}
\caption{Quantitative comparison on WebPhoto~\cite{GFPGAN}. Text color marks the \textcolor{red}{best} and \textcolor{blue}{second-best} scores. Row shading distinguishes {\setlength{\fboxsep}{1pt}\colorbox{lightblue}{general-purpose} and \colorbox{lightyellow}{face-specific}} SR methods.}
\label{tab:face_comp}
\footnotesize
\vspace{-3mm}
\resizebox{\linewidth}{!}{%
\begin{tabular}{lccccc}
\toprule
\multirow{2}{*}{Method}
& \multicolumn{5}{c}{WebPhoto~\cite{GFPGAN}} \\
\cmidrule(lr){2-6}
& NIQE \textcolor{red}{$\downarrow$}
& MUSIQ \textcolor{red}{$\uparrow$}
& MANIQA \textcolor{red}{$\uparrow$}
& CLIPIQA+ \textcolor{red}{$\uparrow$}
& LIQE \textcolor{red}{$\uparrow$} \\
\midrule
\rowcolor{lightblue}
ODTSR~\cite{ODTSR}
& 5.414 & 65.81 & 0.3991 & 0.4431 & 3.296 \\
\rowcolor{lightblue}
StrSR~\cite{STRSR}
& 5.817 & 70.96 & \textcolor{red}{0.5316}
& 0.5622 & 4.190 \\
\rowcolor{lightblue}
TEASR~\cite{TeaSR}
& 5.989 & 69.94 & 0.4590 & 0.4994 & 3.625 \\
\rowcolor{lightyellow}
CodeFormer~\cite{codeformer}
& 4.627 & 74.00 & 0.5034 & 0.6045
& \textcolor{red}{4.462} \\
\rowcolor{lightyellow}
OSDFace~\cite{osdface}
& \textcolor{red}{3.986} & 73.93 & 0.5162
& 0.6204 & \textcolor{blue}{4.385} \\
\rowcolor{lightyellow}
Z-Image-Face~\cite{zimage}
& 4.618
& \textcolor{blue}{74.23}
& 0.5156
& \textcolor{blue}{0.6231}
& 4.221 \\
\textbf{Ours}
& \textcolor{blue}{4.330}
& \textcolor{red}{75.05}
& \textcolor{blue}{0.5207}
& \textcolor{red}{0.6414}
& 4.320 \\
\bottomrule
\end{tabular}%
}
\end{minipage}
\vspace{-6mm}
\end{table*}

\subsection{Comparisons with the state of the art}
\noindent \textbf{Evaluations on the real-world datasets.}
We first compare our approach with state-of-the-art image SR methods including  SUPIR~\cite{SUPIR}, FaithDiff~\cite{FaithDiff}, GDPO-SR~\cite{gdposr}, CODSR~\cite{CODSR}, OMGSR~\cite{OMGSR}, ODTSR~\cite{ODTSR}, TEASR~\cite{TeaSR} and StrSR~\cite{STRSR} on real-world benchmarks.
As paired ground-truth images are unavailable for real-world inputs, we evaluate restoration quality using no-reference metrics, including MUSIQ~\cite{Musiq}, CLIPIQA+~\cite{CLIPIQA}, NIQE~\cite{NIQE}, MANIQA~\cite{MANIQA}, MANIQA-PIPAL~\cite{MANIQA}, and LIQE~\cite{LIQE}. 
\Cref{tab:real_world_comp} shows the quantitative results.
Our method outperforms all compared methods in CLIPIQA+, MANIQA, and MANIQA-PIPAL across all benchmarks, increasing these scores by at least 0.0280, 0.0187, and 0.0183, respectively.
Note that our method also ranks first or second in MUSIQ and LIQE on the challenging HW\_Track1, HW\_Track2, and OPPO\_Tele datasets, further demonstrating its effectiveness in challenging real-world scenarios.

\Cref{fig: vis_real_comp} compares restoration results on three real-world examples from HW\_Track1 and OPPO\_Tele.
The first LQ image contains English lettering with distorted strokes.
Methods~\cite{FaithDiff,gdposr} built on generative backbones~\cite{SDXL,SD} with limited text-rendering capabilities struggle to recover the shapes of individual letters.
Even with backbones~\cite{qwenimage,zimage,flux} that render text more reliably, other methods~\cite{ODTSR,TeaSR,STRSR,OMGSR} produce irregular or merged strokes.
In contrast, our method uses text-adapted priors to restore distinct letters with better stroke fidelity.
The second example shows a basket whose diagonal slats remain discernible in the LQ input.
Competing methods~\cite{SUPIR,FaithDiff,gdposr,STRSR,TeaSR} suffer from indistinct slat boundaries or distortions in the lattice pattern.
OMGSR~\cite{OMGSR} turns the slats into a vertical grid, whereas our method faithfully restores their diagonal arrangement.
In the third example, competing methods~\cite{SUPIR,FaithDiff,gdposr,STRSR,TeaSR,ODTSR} oversmooth foliage textures, whereas ours recovers fine leaf detail.
Even within the general content category, the basket and foliage call for different degrees of enhancement.
AESM addresses these needs by adapting enhancement strength to each region.

\noindent \textbf{Evaluations on real-world text images.} We evaluate AGPOSR on Real-CE-Val~\cite{RealCE} using the TADiSR test list~\cite{TADiSR}.
Baselines include general-purpose SR methods~\cite{ODTSR,STRSR,TeaSR}, text restoration methods~\cite{TADiSR,marconet}, and Z-Image-Text, a text-adapted variant of Z-Image~\cite{zimage}.
Z-Image-Text adopts degradation settings in~\cite{tiger} and restoration objective of~\cite{OMGSR}, augmented with CDC loss~\cite{CDC}.
We assess perceptual quality within text regions using LPIPS~\cite{LPIPS} and MANIQA, and text fidelity using OCR-based recognition accuracy (OCR-A)~\cite{TADiSR}, normalized edit distance (NED)~\cite{RealCE}, and word accuracy (ACC)~\cite{RealCE}.
As shown in \Cref{tab:text_comp}, our method recovers high-quality text structures.

\begin{table}[!t]
\vspace{2mm}
\centering
\fontsize{7.5pt}{9pt}\selectfont
\setlength{\tabcolsep}{3pt}
\caption{Effectiveness of CAPO on Real-CE-Val and HW\_Track1.}
\label{tab: ablation_capo}
\vspace{-3mm}
\resizebox{1.0\columnwidth}{!}{%
  \begin{tabular}{@{}lcccc@{}}
  \toprule
  \multirow{2}{*}{Method}
  & \multirow{2}{*}{~~~~~~~~~~~\makecell{Standard\\MoE}~~~~~~~~~~~}
  & \multirow{2}{*}{~~~~~~~~~~CAPO~~~~~~~~~~}
  & Real-CE-Val~\cite{RealCE}
  & HW\_Track1~\cite{HWTrack1} \\
  \cmidrule(lr){4-4}
  \cmidrule(lr){5-5}
  & & & NED$\uparrow$ & CLIPIQA+$\uparrow$ \\
  \midrule
  Base
  & \XSolidBrush & \XSolidBrush & 0.7808 & 0.4849 \\
  Base\textsubscript{w/ SMoE}
  & \Checkmark & \XSolidBrush & 0.8451 & 0.5129 \\
  Base\textsubscript{w/ CAPO}
  & \XSolidBrush & \Checkmark & \textbf{0.8523} & \textbf{0.5206} \\
  \bottomrule
  \end{tabular}%
}
\vspace{-3mm}
\end{table}

\begin{table}[!t]
\centering
\fontsize{7.5pt}{9pt}\selectfont
\setlength{\tabcolsep}{3pt}
\caption{Effectiveness of the specialize-then-orchestrate strategy.}
\label{tab: ablation_training}
\vspace{-2.5mm}
\resizebox{\columnwidth}{!}{%
  \begin{tabular}{@{}l@{~~~~~~~~~~~~~~~~~~~~~~~~}cc@{}}
  \toprule
  \multirow{2}{*}{Training schedule}
    & ~~~~~~~~~~~~Real-CE-Val~\cite{RealCE}~~~~~~~~~~~~
    & ~~~~~~~~~~~~HW\_Track1~\cite{HWTrack1}~~~~~~~~~~~~ \\
  \cmidrule(lr){2-2}\cmidrule(lr){3-3}
    & NED$\uparrow$ & CLIPIQA+$\uparrow$ \\
  \midrule
  S + M           & 0.8434          & 0.5460          \\
  S                        & 0.8552          & 0.5173          \\
  M                        & 0.8429          & 0.5245          \\
  \addlinespace[1pt]
  S $\rightarrow$ M & \textbf{0.8601} & \textbf{0.5679} \\
  \bottomrule
  \end{tabular}%
}
\vspace{-7mm}
\end{table}

\noindent\textbf{Evaluations on real-world face images.} We evaluate AGPOSR on WebPhoto~\cite{GFPGAN} against the same three SR methods~\cite{ODTSR,STRSR,TeaSR}, two face restoration methods~\cite{osdface,codeformer}, and the face-adapted Z-Image variant (Z-Image-Face).
Z-Image-Face uses degradation settings of~\cite{codeformer} and training objective~\cite{OMGSR}.
Since WebPhoto lacks paired HQ references, we use the no-reference metrics~\cite{NIQE,Musiq,MANIQA,CLIPIQA,LIQE}.
Our method achieves competitive scores in \Cref{tab:face_comp} and restores more realistic facial details in \Cref{fig: face_comp}.

\begin{figure*}[t]
	\begin{center}
		\includegraphics[width=1\linewidth]{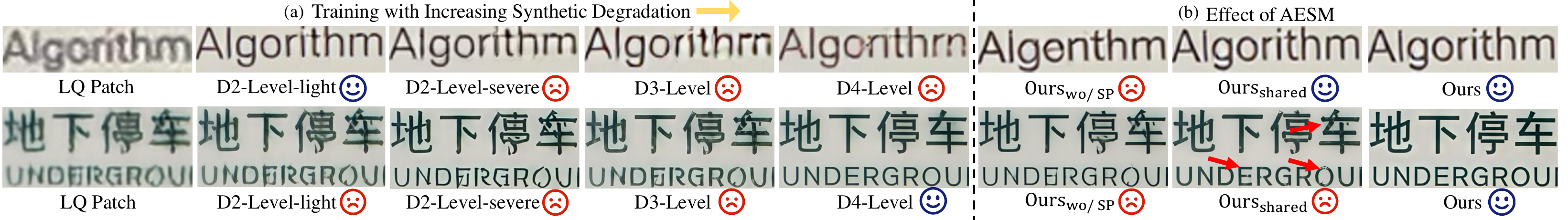}
	\end{center}
        \vspace{-7mm}
	\caption{\textbf{(a)} Complementary restoration behaviors under different training degradations. D2, D3, and D4 denote $\times2$, $\times3$, and $\times4$ downsampling, respectively, while light and severe indicate reduced and default degradation strengths~\cite{Real-ESRGAN}. Details of the degradation settings are provided in the supplementary material. \textbf{(b)} Effectiveness of AESM.
    }
	\label{fig: AESM}
	\vspace{-6mm}
\end{figure*}

\section{Analysis and Discussion}
\label{sec: ablation_study}
Our ablations follow the setup in \Cref{sec: Experiment}.
We assess text fidelity using NED on Real-CE-Val~\cite{RealCE} and perceptual quality using CLIPIQA+ on HW\_Track1~\cite{HWTrack1}.

\noindent \textbf{Effect of CAPO.}
\label{sec:effect of CAPO}
CAPO is proposed to orchestrate content-adapted priors for enhancing their corresponding content regions.
\Cref{tab: ablation_capo} compares the non-MoE baseline trained with the same loss as OMGSR~\cite{OMGSR} (\emph{Base}), a standard MoE variant with learned routing (\emph{Base$_{\text{w/ SMoE}}$}), and the variant incorporating CAPO (\emph{Base$_{\text{w/ CAPO}}$}).
All three variants are trained exclusively on severely degraded inputs. The two MoE variants use the same expert architecture and activate the same number of experts per token. The standard MoE learns token assignment without explicit content labels, whereas CAPO assigns tokens according to detector-derived content labels. Compared with Base, CAPO improves NED by $0.0715$ and CLIPIQA+ by $0.0357$. It also outperforms the standard MoE by $0.0072$ and $0.0077$, respectively. These results support explicit content guidance for expert assignment under the evaluated architecture.

We additionally investigate the effect of the specialize-then-orchestrate strategy. \Cref{tab: ablation_training} compares four expert training strategies: content-specific data only (S), mixed-content data only (M), simultaneous training on both (S+M), and our specialize-then-orchestrate strategy (S $\rightarrow$ M). All variants undergo the same subsequent NDPL training and differ in the preceding expert training strategy. Among the three alternatives, training on (S) alone achieves the highest NED of $0.8552$ but the lowest CLIPIQA+ of $0.5173$, showing different effects on text restoration and overall image quality. The proposed sequential strategy outperforms all three alternatives on both metrics. These results support the proposed training recipe, which establishes content-specific restoration capabilities before coordinating the experts on mixed-content images.

\begin{table}[!t]
\centering
\fontsize{7.5pt}{9pt}\selectfont
\setlength{\tabcolsep}{3pt}
\caption{Effectiveness of AESM on Real-CE-Val and HW\_Track1.}
\label{tab:ablation_aesm}
\vspace{-3mm}
\resizebox{\columnwidth}{!}{%
  \begin{tabular}{@{}lcccc@{}}
  \toprule
  \multirow{2}{*}{Method}
    & \multirow{2}{*}{~~~~~~\shortstack{Strength\\pretraining}~~~~~~}
    & \multirow{2}{*}{~~~~~~\shortstack{Token-wise\\mixing}~~~~~~}
    & Real-CE-Val~\cite{RealCE}
    & HW\_Track1~\cite{HWTrack1} \\
  \cmidrule(lr){4-4}\cmidrule(lr){5-5}
    & & & NED$\uparrow$ & CLIPIQA+$\uparrow$ \\
  \midrule
  Ours\textsubscript{w/o SP}
    & \XSolidBrush & \Checkmark & 0.8193 & 0.4813 \\
  Ours\textsubscript{shared}
    & \Checkmark & \XSolidBrush & 0.8577 & 0.5495 \\
  Ours
    & \Checkmark & \Checkmark & \textbf{0.8601} & \textbf{0.5679} \\
  \bottomrule
  \end{tabular}%
}
\vspace{-7mm}
\end{table}

\noindent \textbf{Effect of AESM.}
\label{sec:effect of AESM}
AESM combines the responses of conservative and aggressive expert variants trained under different degradation conditions. \Cref{fig: AESM}(a) examines how training degradations affect restoration behavior. A milder configuration produces more legible character strokes in the upper example, whereas a stronger degradation configuration yields clearer strokes in the lower example. The local advantages of these configurations therefore vary across the displayed inputs. This motivates using complementary expert variants as endpoints for strength modulation.

To assess the benefit of explicitly establishing strength endpoints, we compare AESM with a variant (\emph{Ours$_{\text{w/o SP}}$}) that retains two FFN experts per content type and the same token-wise mixing mechanism.
This variant omits strength-specific pretraining and jointly trains the router and experts on randomly degraded inputs from the outset.
Our approach improves NED on Real-CE-Val by $0.0408$ in \Cref{tab:ablation_aesm} and yields more legible character strokes in \Cref{fig: AESM}(b).
To assess the benefit of token-wise mixing, we compare AESM with \emph{Ours$_{\text{shared}}$}, which retains strength-specific pretraining but shares a single pair of mixing weights across tokens of the same content type within each image.
\Cref{tab:ablation_aesm} shows that token-wise mixing improves NED by $0.0024$ and CLIPIQA+ by $0.0184$ over \emph{Ours$_{\text{shared}}$}, and yields more continuous character strokes in the bottom example of \Cref{fig: AESM}(b).

\begin{table}[t]
\centering
\caption{Effectiveness of NDPL on Real-CE-Val and HW\_Track1.}
\vspace{-3mm}
\label{tab:ablation_negative}
\footnotesize
\resizebox{1.0\columnwidth}{!}{%
\begin{tabular}{lcccccc}
\toprule
\multirow{2}{*}{Method}
& \multicolumn{2}{c}{Positive Sample}
& \multicolumn{2}{c}{Fidelity Assessment}
& Real-CE-Val~\cite{RealCE}
& HW\_Track1~\cite{HWTrack1} \\
\cmidrule(lr){2-3}
\cmidrule(lr){4-5}
\cmidrule(lr){6-6}
\cmidrule(lr){7-7}
& Candidates & GT
& IQA & MLLM
& NED $\uparrow$
& CLIPIQA+ $\uparrow$ \\
\midrule
Ours$_{\text{w/o ndpl}}$
& \XSolidBrush & \XSolidBrush
& \XSolidBrush & \XSolidBrush
& 0.8379 & 0.4232 \\

Ours$_{\text{w/o GT-pos}}$
& \Checkmark & \XSolidBrush
& \XSolidBrush & \Checkmark
& 0.8476 & 0.5161 \\

Ours$_{\text{w/ IQA-neg}}$
& \XSolidBrush & \Checkmark
& \Checkmark & \XSolidBrush
& 0.8498 & 0.5618 \\

Ours
& \XSolidBrush & \Checkmark
& \XSolidBrush & \Checkmark
& \textbf{0.8601} & \textbf{0.5679} \\
\bottomrule
\end{tabular}%
}
\vspace{-3mm}
\end{table}
\begin{figure}[!t]
\centering
\scriptsize
\setlength{\tabcolsep}{0pt}
\resizebox{1.0\columnwidth}{!}{
\begin{tabular}{@{}ccccc@{}}

\includegraphics[width=0.185\linewidth]{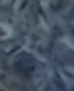} &
\hspace{1mm}\includegraphics[width=0.185\linewidth]{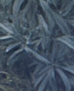} &
\hspace{1mm}\includegraphics[width=0.185\linewidth]{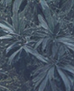} &
\hspace{1mm}\includegraphics[width=0.185\linewidth]{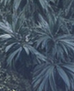} &
\hspace{1mm}\includegraphics[width=0.185\linewidth]{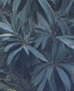} \\

\includegraphics[width=0.185\linewidth]{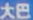} &
\hspace{1mm}\includegraphics[width=0.185\linewidth]{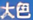} &
\hspace{1mm}\includegraphics[width=0.185\linewidth]{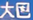} &
\hspace{1mm}\includegraphics[width=0.185\linewidth]{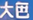} &
\hspace{1mm}\includegraphics[width=0.185\linewidth]{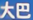} \\

(a) LQ patch &
(b) Ours$_{\text{w/o ndpl}}$ &
(c) Ours$_{\text{w/o GT-pos}}$ &
(d) Ours$_{\text{w/ IQA-neg}}$ &
(e) Ours \\

\end{tabular}}
\vspace{-3mm}
\caption{Effectiveness of NDPL on OPPO Find X9 Ultra images.}
\label{fig: effectiveness_ndpl}
\vspace{-7.5mm}
\end{figure}

\noindent \textbf{Effect of NDPL.}
\label{sec:effect of NDLS}
We first compare our AGPOSR with a variant trained under the same protocol using only the original restoration objective~\cite{OMGSR} supplemented by the CDC loss for text images (\emph{Ours$_{\text{w/o ndpl}}$}).
As shown in \Cref{tab:ablation_negative}, incorporating NDPL increases NED by $0.0222$ and CLIPIQA+ by $0.1447$. These improvements support complementing restoration supervision with preferences constructed from alternative restoration outputs. \Cref{fig: effectiveness_ndpl}(b) and (e) illustrate that the full model produces more natural-looking foliage and more regular character strokes.

To examine the choice of positive reference, we compare AGPOSR with \emph{Ours$_{\text{w/o GT-pos}}$}, which uses MLLM-selected restoration candidates as positives while keeping the negative samples unchanged. Compared with this baseline, our method improves NED by $0.0125$ and CLIPIQA+ by $0.0518$. This comparison supports using the GT as a reliable positive reference when paired supervision is available. 

With the GT positive reference fixed, we compare our MLLM-based negative selection with IQA-based negative selection (\emph{Ours$_{\text{w/ IQA-neg}}$}) in \Cref{tab:ablation_negative}.
Using the MLLM to select negatives improves NED by $0.0103$ and CLIPIQA+ by $0.0061$.
Together, these comparisons support the use of GT positives and MLLM-selected negatives in NDPL.

\section{Conclusion}
We have presented AGPOSR, a framework that orchestrates generative priors for region-adaptive image SR. CAPO first trains content-specific experts, then coordinates them within a shared backbone for coherent restoration across regions. We further introduce AESM, which interpolates conservative and aggressive expert responses to provide a continuous spectrum of enhancement strengths, ranging from conservative fidelity preservation to aggressive detail generation. NDPL guides regional strength selection by favoring the ground truth over the least faithful candidate. AGPOSR achieves favorable results on real-world benchmarks for general image, text, and face restoration.

\section*{LLM Usage Statement}
During manuscript preparation, we used OpenAI’s ChatGPT to improve the logical flow of the text and correct grammatical errors. The authors take full responsibility for the final text.

{
    \small
    \bibliographystyle{ieeenat_fullname}
    \bibliography{main}
}

\newgeometry{margin=18mm}
\onecolumn

\newcolumntype{Y}{>{\centering\arraybackslash}X}

\begin{center}
    {\Large\bfseries \thetitle\par}
    \vspace{0.5em}
    {\Large Supplementary Material\par}
    \vspace{1em}
\end{center}

\section*{\centering Overview}
%

In this supplementary material, we first present additional analyses to further evaluate the effectiveness of token-wise mixing in AESM, as detailed in Section~\ref{sec:global_vs_local}. 
We then provide further details on method implementation and experimental settings in Section~\ref{sec:implementation_details}.
Section \ref{sec:degradation-configurations} specifies the degradation configurations used for each content type.
Moreover, we compare the inference efficiency of AGPOSR with that of existing methods in Section~\ref{sec:inference_speed}.
Finally, we present additional quantitative and qualitative comparisons with other methods in Section~\ref{sec:more_visual_results}.

\section{Further Analysis of Token-wise Strength Modulation}
\label{sec:global_vs_local}

\begin{figure*}[!h]
    \centering
    \includegraphics[width=\linewidth]{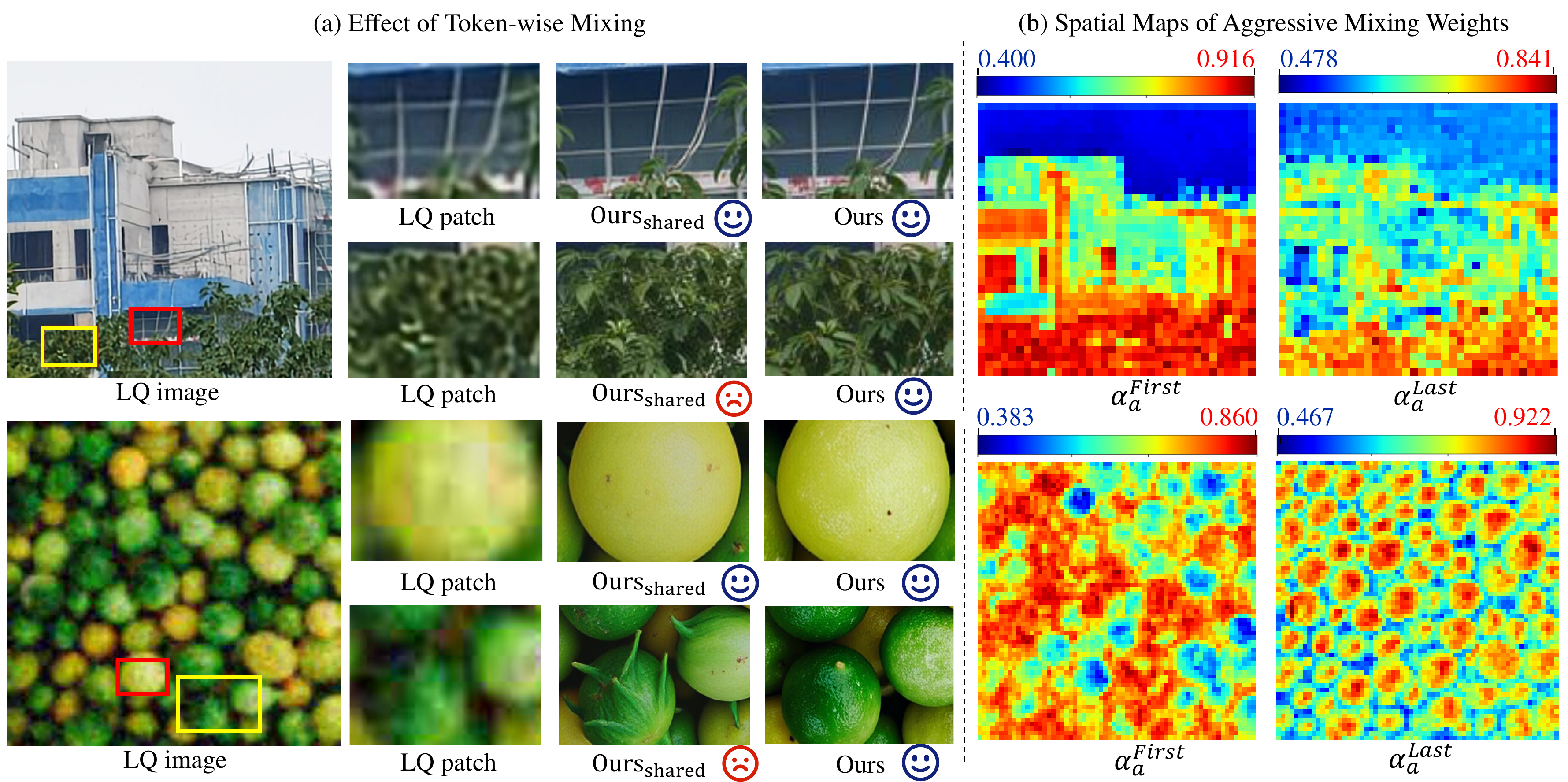}

    \caption{
       (a) Effect of token-wise mixing. (b) Spatial routing maps $\alpha_a$ of aggressive mixing weights in \emph{Ours}. The maps labeled $\alpha_a^{First}$ and $\alpha_a^{Last}$ visualize the aggressive mixing weights predicted by the AESM routers in the first and last Transformer blocks, respectively. 
       Each router is associated with the $W_1$ linear layer in the FFN of its respective block. 
       The corresponding conservative mixing weights are computed as $\alpha_c = 1 - \alpha_a$. Each routing map is independently min-max normalized for visualization clarity, with its original value range indicated alongside the color bar.
    }
    \label{fig:global_vs_local}
\end{figure*}

Extending the AESM analysis in Sec. 5 of the main paper, we further validate the effectiveness of token-wise mixing. As shown in \Cref{fig:global_vs_local}, \emph{Ours$_{\text{shared}}$}, which assigns the same mixing weights to tokens of the same content type within an image, struggles to accommodate heterogeneous local restoration requirements, resulting in unnatural foliage and hallucinated structures around the fruit. In contrast, our token-wise mixing (\emph{Ours}) yields more coherent structures and natural details. The spatial routing maps on the right further reveal variations in aggressive mixing weights across different regions, illustrating the flexibility of AESM in adapting enhancement strengths to local restoration needs. Together, these observations support the advantage of token-wise modulation over shared mixing.

\clearpage

\section{Details of Method Implementation and Experimental Settings}
\label{sec:implementation_details}

\subsection{Mixed-content Data Construction}
We construct training samples for three mixed-content scenarios: text-general, text-general-face, and face-general. Specifically, we first detect text bounding boxes in images from RCTW-17~\cite{RCTW-17} and Real-CE-train~\cite{RealCE} and crop individual text lines to obtain text patches. Following TADiSR~\cite{TADiSR}, we discard text patches with a small ratio of the longer side length to the number of characters to ensure sufficient character-level spatial resolution. For the text-general scenario, we randomly sample two to four retained text patches and paste them onto each HQ patch from LSDIR~\cite{LSDIR}. For the text-general-face scenario, we follow the same synthesis procedure but use HQ patches from InScene~\cite{Inscence} as backgrounds to incorporate facial content. To reflect realistic mixed-content cases, we allow overlaps between pasted text patches and facial regions. For the face-general scenario, we directly use InScene images for training.

\subsection{Content-Label Mask Construction}
\label{sec:content_label}
This section provides further details on the content-label mask construction described in the main paper.
We construct a content-label mask using the bounding boxes predicted by text and face detectors.
Pixels within each bounding box are assigned the corresponding content label, whereas pixels outside all detected boxes are labeled as general content.
For overlapping text and face regions, we apply a user-configurable priority rule that allows users to manually specify which category takes precedence, with text prioritized over faces by default.
To account for such overlaps during inference, we allow overlaps between text patches and facial regions during mixed-content data construction.
During training, we randomly prioritize either text or faces when constructing the content-label mask, enabling the network to better handle overlapping content regions under different priority settings at inference time.
We then downsample the mask to obtain token-level content labels.
For each token, we check whether its corresponding image region contains any text or face pixels.
If only one of these two categories is present, the token is assigned the corresponding label.
If both are present, the label is determined by the same priority rule.
Tokens whose corresponding regions contain neither category are labeled as general content.
Finally, the downsampled mask is flattened to align spatially with the DiT token sequence.

\subsection{Offline Candidate Construction}
\label{sec:ndpl_candidate}
As illustrated in Stage 3 of Fig. 2 in the main paper, we construct candidates offline by enumerating combinations of conservative and aggressive variants across the content-specific experts.
Given an LQ image, we identify the content categories present using its content-label mask.
For each category, we select either the conservative or aggressive variant of the corresponding expert and route all tokens belonging to that category to the selected variant.
Each combination therefore specifies an expert configuration for the entire image and produces one restored candidate.
Enumerating all such combinations yields $2^V$ candidate configurations, where $V$ denotes the number of content categories present in the input.
For example, an input containing text and general content yields four configurations by pairing each text expert variant with each general-content expert variant.
The corresponding restored outputs form the offline candidate set shown in Fig. 2.

\subsection{Prompt for MLLM-Based Candidate Selection}
\label{sec:mllm_prompt}

We use Qwen3.8-27B as an image-quality judge to select negative samples from the offline restoration candidates.
For each LQ image, the model receives the corresponding high-quality ground-truth (GT) image, followed by candidates generated under different expert configurations.
The model is instructed to assess each candidate against the shared GT reference, considering detail mismatches, structural distortions, and color shifts in general content, identity inconsistencies in faces, and character distortions in text.
It then integrates these assessments across content regions and selects the candidate with the most severe overall fidelity violations as the negative sample.
The following illustrates the system and user prompts for the four-candidate case.

\clearpage
\paragraph{System prompt.}
\begin{verbatim}
You are an expert image-quality judge for super-resolution (SR)
tasks. Compare four SR candidates against the same high-quality
ground-truth (GT) image.

Assess each candidate for fidelity violations in the content
categories present:
- General content: detail and texture mismatches, structural
  distortions, and color or brightness shifts.
- Faces: identity inconsistencies.
- Text: character distortions.

Also consider visible degradation and artifacts relative to GT.
Combine your assessments across the relevant content regions
and select the candidate with the most severe overall fidelity
violations. This candidate will serve as the negative sample.

Return only valid JSON. Do not include markdown, comments,
or additional text outside the JSON object.
\end{verbatim}

\paragraph{User prompt.}
\begin{verbatim}
You are given five images:
1. The high-quality ground-truth (GT) image.
2. SR candidate 1.
3. SR candidate 2.
4. SR candidate 3.
5. SR candidate 4.

All four candidates restore the same scene and are generated
under different expert configurations.

Compare each candidate against GT using the content-specific
criteria above. Considering the violations across all relevant
content regions, which candidate has the most severe overall
fidelity violations and should be selected as the negative sample?

Return a JSON object containing exactly these two keys:
{
  "idx": 1,
  "explanation": "brief reason"
}

Rules:
- "idx" must be an integer from 1 to 4.
- "idx": 1 refers to SR candidate 1, the second input image.
- "idx": 2 refers to SR candidate 2, the third input image.
- "idx": 3 refers to SR candidate 3, the fourth input image.
- "idx": 4 refers to SR candidate 4, the fifth input image.
- The explanation should briefly justify the selection by
  comparing the candidates against GT and identifying the
  content-specific fidelity violations that support the decision.
\end{verbatim}

The returned index follows the candidate order rather than the
position in the complete image sequence.
For example, \texttt{idx=1} denotes the first SR candidate.
The same assessment criteria and selection rule apply to inputs containing a single content category (two candidates) or all three content categories (eight candidates).
If a response generated in thinking mode does not contain a valid
candidate index, we issue a text-only follow-up requesting a JSON
decision based on the existing assessment and the same
candidate-to-index mapping.

\clearpage

\subsection{Detailed Settings of Degradation Modeling}
\label{sec:degradation_settings}

We report the detailed parameter settings of our degradation modeling in
Table~\ref{tab:degradation-settings}. We consider five degradation configurations:
D2-Level-light, D2-Level-mid, D2-Level-severe, D3-Level, and D4-Level.
Here, D2, D3, and D4 denote the final downsampling factors.
Specifically, we resize the image to the desired LR resolution, with its
height and width reduced to $1/2$, $1/3$, and $1/4$ of the original dimensions
for D2, D3, and D4, respectively.
D2-Level includes three variants with different blur and noise settings.
D3-Level shares the same degradation parameter settings as D2-Level-severe,
except for the downsampling factor.
D4-Level widens the resize and noise ranges and permits lower JPEG quality factors.

\begingroup
\footnotesize
\setlength{\tabcolsep}{3pt}
\renewcommand{\arraystretch}{1.12}
\setlength{\LTcapwidth}{\linewidth}

\begin{longtable}{
    >{\centering\arraybackslash}p{1.65cm}|
    >{\centering\arraybackslash}p{1.15cm}|
    >{\centering\arraybackslash}p{3.80cm}|
    >{\centering\arraybackslash}p{2.05cm}|
    >{\centering\arraybackslash}p{2.05cm}
}
    \caption{Detailed parameter settings of the five degradation configurations.
    Here, `-' indicates that the operation is not activated or is not applicable;
    [a, bl, bc] denote the resize modes of [area, bilinear, bicubic];
    [G, P] denote the noise types of [Gaussian, Poisson];
    $m$ is an integer, and kernel sizes are specified before zero-padding.
    The sinc kernel entries refer to the final sinc filter, with $\omega_c$
    denoting its cutoff frequency.
    R-J and J-R indicate the different operating orders of resizing and JPEG compression.
    D2, D3, and D4 denote overall downsampling factors of $2$, $3$, and $4$,
    respectively; the scale-factor rows specify the resize ranges
    within each degradation stage.}
    \label{tab:degradation-settings}\\

    \toprule
    \multirow{2}{*}{Level}
    & \multirow{2}{*}{Operation}
    & \multirow{2}{*}{Parameter}
    & Stage 1
    & Stage 2\\*
    &&& Range & Range\\*
    \midrule
    \endfirsthead

    \multicolumn{5}{c}{\tablename~\thetable\ (continued)}\\
    \toprule
    \multirow{2}{*}{Level}
    & \multirow{2}{*}{Operation}
    & \multirow{2}{*}{Parameter}
    & Stage 1
    & Stage 2\\*
    &&& Range & Range\\*
    \midrule
    \endhead

    \midrule
    \multicolumn{5}{r}{Continued on next page}\\
    \endfoot

    \bottomrule
    \endlastfoot

    \multirow{16}{*}{\shortstack{D2-Level-\\light}}
    & \multirow{6}{*}{Blur}
    & kernel size $[2m+1]$
    & $m\in[2,5]$ & -\\*
    && standard deviation $\sigma_1$
    & $[0.2,1.5]$ & -\\*
    && standard deviation $\sigma_2$
    & $[0.2,1.5]$ & -\\*
    && rotation angle $\theta$ (rad) 
    & $[-\pi,\pi]$ & -\\*
    && sinc kernel size $[2m+1]$
    & - & $m\in[2,5]$\\*
    && $\omega_c$ of sinc kernel
    & - & $[\pi/3,\pi]$\\*
    \cmidrule(lr){2-5}
    & \multirow{3}{*}{Resize}
    & [up, down, keep]
    & $[0.2,0.7,0.1]$ & $[0.3,0.4,0.3]$\\*
    && scale factor
    & $[0.3,1.5]$ & $[0.6,1.2]$\\*
    && resize mode
    & [a, bl, bc] & [a, bl, bc]\\*
    \cmidrule(lr){2-5}
    & \multirow{4}{*}{Noise}
    & type
    & - & -\\*
    && sigma of Gaussian
    & - & -\\*
    && scale of Poisson
    & - & -\\*
    && gray probability
    & - & -\\*
    \cmidrule(lr){2-5}
    & \multirow{3}{*}{JPEG}
    & quality factor
    & $[60,95]$ & $[60,100]$\\*
    && operating order
    & - & R-J or J-R\\*
    && mode of final resize
    & - & [a, bl, bc]\\
    \midrule
    
    \multirow{16}{*}{\shortstack{D2-Level-\\mid}}
    & \multirow{6}{*}{Blur}
    & kernel size $[2m+1]$
    & $m\in[2,5]$ & $m\in[2,5]$\\*
    && standard deviation $\sigma_1$
    & $[0.2,1.5]$ & $[0.2,0.75]$\\*
    && standard deviation $\sigma_2$
    & $[0.2,1.5]$ & $[0.2,0.75]$\\*
    && rotation angle $\theta$ (rad) 
    & $[-\pi,\pi]$ & $[-\pi,\pi]$\\*
    && sinc kernel size $[2m+1]$
    & - & $m\in[2,5]$\\*
    && $\omega_c$ of sinc kernel
    & - & $[\pi/3,\pi]$\\*
    \cmidrule(lr){2-5}
    & \multirow{3}{*}{Resize}
    & [up, down, keep]
    & $[0.2,0.7,0.1]$ & $[0.3,0.4,0.3]$\\*
    && scale factor
    & $[0.3,1.5]$ & $[0.6,1.2]$\\*
    && resize mode
    & [a, bl, bc] & [a, bl, bc]\\*
    \cmidrule(lr){2-5}
    & \multirow{4}{*}{Noise}
    & type
    & - & -\\*
    && sigma of Gaussian
    & - & -\\*
    && scale of Poisson
    & - & -\\*
    && gray probability
    & - & -\\*
    \cmidrule(lr){2-5}
    & \multirow{3}{*}{JPEG}
    & quality factor
    & $[60,95]$ & $[60,100]$\\*
    && operating order
    & - & R-J or J-R\\*
    && mode of final resize
    & - & [a, bl, bc]\\
    \midrule
    \newpage

    \multirow{16}{*}{\shortstack{D2-Level-\\severe}}
    & \multirow{6}{*}{Blur}
    & kernel size $[2m+1]$
    & $m\in[2,10]$ & $m\in[2,10]$\\*
    && standard deviation $\sigma_1$
    & $[0.2,3]$ & $[0.2,1.5]$\\*
    && standard deviation $\sigma_2$
    & $[0.2,3]$ & $[0.2,1.5]$\\*
    && rotation angle $\theta$ (rad) 
    & $[-\pi,\pi]$ & $[-\pi,\pi]$\\*
    && sinc kernel size $[2m+1]$
    & - & $m\in[2,10]$\\*
    && $\omega_c$ of sinc kernel
    & - & $[\pi/3,\pi]$\\*
    \cmidrule(lr){2-5}
    & \multirow{3}{*}{Resize}
    & [up, down, keep]
    & $[0.2,0.7,0.1]$ & $[0.3,0.4,0.3]$\\*
    && scale factor
    & $[0.3,1.5]$ & $[0.6,1.2]$\\*
    && resize mode
    & [a, bl, bc] & [a, bl, bc]\\*
    \cmidrule(lr){2-5}
    & \multirow{4}{*}{Noise}
    & type
    & [G, P] & [G, P]\\*
    && sigma of Gaussian
    & $[1,15]$ & $[1,12]$\\*
    && scale of Poisson
    & $[0.05,2.0]$ & $[0.05,1.0]$\\*
    && gray probability
    & $0.4$ & $0.4$\\*
    \cmidrule(lr){2-5}
    & \multirow{3}{*}{JPEG}
    & quality factor
    & $[60,95]$ & $[60,100]$\\*
    && operating order
    & - & R-J or J-R\\*
    && mode of final resize
    & - & [a, bl, bc]\\
    \midrule

    \multirow{16}{*}{D3-Level}
    & \multirow{6}{*}{Blur}
    & kernel size $[2m+1]$
    & $m\in[2,10]$ & $m\in[2,10]$\\*
    && standard deviation $\sigma_1$
    & $[0.2,3]$ & $[0.2,1.5]$\\*
    && standard deviation $\sigma_2$
    & $[0.2,3]$ & $[0.2,1.5]$\\*
    && rotation angle $\theta$ (rad) 
    & $[-\pi,\pi]$ & $[-\pi,\pi]$\\*
    && sinc kernel size $[2m+1]$
    & - & $m\in[2,10]$\\*
    && $\omega_c$ of sinc kernel
    & - & $[\pi/3,\pi]$\\*
    \cmidrule(lr){2-5}
    & \multirow{3}{*}{Resize}
    & [up, down, keep]
    & $[0.2,0.7,0.1]$ & $[0.3,0.4,0.3]$\\*
    && scale factor
    & $[0.3,1.5]$ & $[0.6,1.2]$\\*
    && resize mode
    & [a, bl, bc] & [a, bl, bc]\\*
    \cmidrule(lr){2-5}
    & \multirow{4}{*}{Noise}
    & type
    & [G, P] & [G, P]\\*
    && sigma of Gaussian
    & $[1,15]$ & $[1,12]$\\*
    && scale of Poisson
    & $[0.05,2.0]$ & $[0.05,1.0]$\\*
    && gray probability
    & $0.4$ & $0.4$\\*
    \cmidrule(lr){2-5}
    & \multirow{3}{*}{JPEG}
    & quality factor
    & $[60,95]$ & $[60,100]$\\*
    && operating order
    & - & R-J or J-R\\*
    && mode of final resize
    & - & [a, bl, bc]\\
    \midrule

    \multirow{16}{*}{D4-Level}
    & \multirow{6}{*}{Blur}
    & kernel size $[2m+1]$
    & $m\in[2,10]$ & $m\in[2,10]$\\*
    && standard deviation $\sigma_1$
    & $[0.2,3]$ & $[0.2,1.5]$\\*
    && standard deviation $\sigma_2$
    & $[0.2,3]$ & $[0.2,1.5]$\\*
    && rotation angle $\theta$ (rad) 
    & $[-\pi,\pi]$ & $[-\pi,\pi]$\\*
    && sinc kernel size $[2m+1]$
    & - & $m\in[2,10]$\\*
    && $\omega_c$ of sinc kernel
    & - & $[\pi/3,\pi]$\\*
    \cmidrule(lr){2-5}
    & \multirow{3}{*}{Resize}
    & [up, down, keep]
    & $[0.2,0.7,0.1]$ & $[0.3,0.4,0.3]$\\*
    && scale factor
    & $[0.15,1.5]$ & $[0.3,1.2]$\\*
    && resize mode
    & [a, bl, bc] & [a, bl, bc]\\*
    \cmidrule(lr){2-5}
    & \multirow{4}{*}{Noise}
    & type
    & [G, P] & [G, P]\\*
    && sigma of Gaussian
    & $[1,30]$ & $[1,25]$\\*
    && scale of Poisson
    & $[0.05,3.0]$ & $[0.05,2.5]$\\*
    && gray probability
    & $0.4$ & $0.4$\\*
    \cmidrule(lr){2-5}
    & \multirow{3}{*}{JPEG}
    & quality factor
    & $[30,95]$ & $[30,95]$\\*
    && operating order
    & - & R-J or J-R\\*
    && mode of final resize
    & - & [a, bl, bc]\\

\end{longtable}
\endgroup

\clearpage

\section{Degradation Configurations}
\label{sec:degradation-configurations}

We adopt content-specific degradation configurations for text,
face, and general images. As detailed in
\Cref{tab:expert-degradation}, mild degradation corresponds to
D2-Level-light for text and face images and D2-Level-mid for
general images, while severe degradation corresponds to
D4-Level for all three content types.
These configurations are employed for training the conservative expert $E_c$ and the aggressive expert $E_a$, respectively, during the expert specialization and orchestration stages (Stages 1 and 2 in Fig. 2 of the main paper).

For random degradation, we follow the same synthesis pipeline
but randomly sample degradation configurations ranging from
D2-Level-light to D4-Level for text and face images, and from
D2-Level-mid to D4-Level for general images, as defined in
\Cref{tab:degradation-settings}.

\begin{table}[!h]
    \centering
    \caption{Content-specific degradation configurations for
    mild and severe degradations. Detailed degradation parameters
    are provided in \Cref{tab:degradation-settings}.}
    \label{tab:expert-degradation}

    \normalfont
    \normalsize
    \setlength{\tabcolsep}{6pt}
    \renewcommand{\arraystretch}{1.1}

    \begin{tabular}{lccc}
        \toprule
        Degradation & Text & Face & General \\
        \midrule
        Mild
        & D2-Level-light & D2-Level-light & D2-Level-mid \\
        Severe
        & D4-Level & D4-Level & D4-Level \\
        \bottomrule
    \end{tabular}
\end{table}


\section{Inference Efficiency}
\label{sec:inference_speed}

We compare the inference time and peak GPU memory usage of AGPOSR with existing diffusion-based SR methods. As shown in Table~\ref{tab:runtime}, all methods are evaluated on an NVIDIA A800 GPU using $1024\times1024$ images. Running time includes VAE encoding, backbone inference, VAE decoding, and method-specific auxiliary processing. Despite the additional overhead of face and text detection, AGPOSR achieves the second-fastest inference time of $0.8915$ seconds, outperforming most competing methods~\cite{DiT4SR,STRSR,TeaSR,ODTSR}. Moreover, AGPOSR achieves the lowest peak GPU memory usage of $15.42$ GiB among all compared methods, demonstrating its memory efficiency while maintaining competitive inference speed.

\begin{table}[!h]
\centering
\vspace{-4mm}
\caption{Inference efficiency comparison of diffusion-based SR methods
at $1024\times1024$ resolution. Running time includes VAE encoding,
backbone inference, VAE decoding, and auxiliary processing
required by each method, including LLaVA for DiT4SR, Qwen3-VL for StrSR,
and text and face detection for Ours.
All methods are evaluated on an NVIDIA A800 GPU.
The best and second-best results are highlighted in
\textcolor{red}{red} and \textcolor{blue}{blue}, respectively.}
\label{tab:runtime}

\normalfont
\small
\setlength{\tabcolsep}{3pt}
\renewcommand{\arraystretch}{1.05}

\begin{tabular}{@{}lcccccc@{}}
\toprule
 & DiT4SR~\cite{DiT4SR}
 & StrSR~\cite{STRSR}
 & TEASR~\cite{TeaSR}
 & OMGSR~\cite{OMGSR}
 & ODTSR~\cite{ODTSR}
 & Ours \\
 & SD3.5
 & Z-Image
 & Qwen-Image
 & FLUX
 & Qwen-Image
 & Z-Image \\
\midrule
Inference Steps
 & 40 & 1 & 1 & 1 & 1 & 1 \\
Running Time (s)
 & 38.6487
 & 0.9874
 & 1.4967
 & \textcolor{red}{0.6844}
 & 1.6099
 & \textcolor{blue}{0.8915} \\
Peak GPU Memory (GiB)
 & 33.36
 & 27.04
 & 58.13
 & \textcolor{blue}{24.74}
 & 39.34
 & \textcolor{red}{15.42} \\
\bottomrule
\end{tabular}
\vspace{-4mm}
\end{table}

\section{More Quantitative and Qualitative Results}
\label{sec:more_visual_results}
We report additional quantitative results on ScreenSR~\cite{vosr} and DIV2K-Val~\cite{DIV2K} under real-world and synthetic degradations, respectively.
ScreenSR is a paired SR benchmark constructed using a screen photographing strategy~\cite{vosr}.
To accommodate the minimum inference resolution of $1024\times1024$ required by methods~\cite{SUPIR,FaithDiff,OMGSR}, we upsample the LQ inputs to this resolution for all methods.
The restored outputs are then downsampled to $512\times512$ for evaluation against the HQ references, ensuring a consistent evaluation protocol.
For DIV2K-Val, we crop $1024\times1024$ HQ patches from the DIV2K validation images~\cite{DIV2K} and synthesize their LQ counterparts using the Real-ESRGAN degradation pipeline~\cite{Real-ESRGAN}, with two distinct degradation settings randomly selected for each HQ patch from the five described in Section~\ref{sec:degradation_settings}.
We use reference-based metrics (PSNR, SSIM, LPIPS~\cite{LPIPS}, and DISTS~\cite{DISTS}) and no-reference metrics (MUSIQ~\cite{Musiq}, CLIPIQA+~\cite{CLIPIQA}, NIQE~\cite{NIQE}, MANIQA~\cite{MANIQA}, MANIQA-PIPAL~\cite{MANIQA}, and LIQE~\cite{LIQE}) to evaluate restoration performance.
As shown in Table~\ref{tab:real_world_comp_supp}, our method achieves the best scores on five no-reference metrics (MUSIQ, CLIPIQA+, MANIQA, MANIQA-PIPAL, and LIQE) across both datasets, while attaining the best LPIPS on DIV2K-Val, the second-best LPIPS on ScreenSR, and the second-best DISTS on both datasets.
Figure~\ref{fig:supp_psnr_diff} compares AGPOSR with ODTSR~\cite{ODTSR} on four ScreenSR examples. AGPOSR produces more legible lettering in the second example and sharper structural edges in the fourth, although its PSNR and SSIM are lower by 4.57 dB and approximately 0.1373, respectively, on average across these examples. \Cref{fig: supp_vis_real_comp} provides additional comparisons on real-world inputs.

\begin{table*}[!ht]
\centering
\vspace{-4mm}
\caption{Quantitative comparisons with state-of-the-art methods on the real-world benchmark (\ie, ScreenSR~\cite{vosr}) and the synthetic benchmark (\ie, DIV2K-Val~\cite{DIV2K}). The best and second-best results are highlighted in {\color{red}\textbf{red}} and {\color{blue} blue}, respectively.}
\vspace{-3mm}
\renewcommand\arraystretch{1.08}
\normalsize 
\resizebox{\textwidth}{!}{
\begin{tabular}{l|l|ccccccccc}
\toprule
\multirow{2}{*}{Benchmarks} & \multirow{2}{*}{Metrics} & SUPIR~\cite{SUPIR} & FaithDiff~\cite{FaithDiff} & GDPO-SR~\cite{gdposr} & OMGSR~\cite{OMGSR} & CODSR~\cite{CODSR} & ODTSR~\cite{ODTSR} & TEASR~\cite{TeaSR} & StrSR~\cite{STRSR} & Ours \\
& & {\footnotesize (SDXL)} & {\footnotesize (SDXL)} & {\footnotesize (SD2.1)} & {\footnotesize (FLUX)} & {\footnotesize (SD2.1)} & {\footnotesize (Qwen-Image)} & {\footnotesize (Qwen-Image)} & {\footnotesize (Z-Image)} & {\footnotesize (Z-Image)} \\ \hline

\multirow{10}{*}{ScreenSR~\cite{vosr}}
& PSNR~{\color{red}$\uparrow$}         & {\color{red}25.16} & 24.82 & 24.48 & 23.53 & 24.65 & {\color{blue}25.08} & 25.03 & 22.86 & 21.38 \\
& SSIM~{\color{red}$\uparrow$}         & 0.7488 & 0.7408 & 0.7416 & 0.6949 & {\color{blue}0.7521} & {\color{red}0.7661} & 0.7499 & 0.7046 & 0.6552 \\
& LPIPS~{\color{red}$\downarrow$}      & 0.2100 & 0.1816 & 0.2000 & 0.1923 & 0.1797 & {\color{red}0.1697} & 0.1792 & 0.1987 & {\color{blue}0.1706} \\
& DISTS~{\color{red}$\downarrow$}      & 0.1491 & 0.1356 & 0.1372 & 0.1259 & 0.1274 & {\color{red}0.1195} & 0.1266 & 0.1388 & {\color{blue}0.1216} \\
& MUSIQ~{\color{red}$\uparrow$}        & 64.20 & 69.25 & 69.58 & 70.32 & 70.19 & 70.78 & 68.41 & {\color{blue}70.81} & {\color{red}73.09} \\
& CLIPIQA+~{\color{red}$\uparrow$}     & 0.5704 & 0.5919 & 0.6263 & {\color{blue}0.6632} & 0.6303 & 0.6560 & 0.5935 & 0.6605 & {\color{red}0.7216} \\
& NIQE~{\color{red}$\downarrow$}       & {\color{blue}4.1281} & 4.3726 & 4.6461 & 4.2266 & 4.2936 & 4.3977 & 4.2551 & {\color{red}4.0482} & 4.9186 \\
& MANIQA~{\color{red}$\uparrow$}       & 0.3543 & 0.4075 & 0.4299 & 0.4563 & 0.4359 & 0.4386 & 0.3965 & {\color{blue}0.4749} & {\color{red}0.5968} \\
& MANIQA-PIPAL~{\color{red}$\uparrow$} & 0.6323 & 0.6694 & 0.6880 & 0.7090 & 0.6849 & 0.7023 & 0.6687 & {\color{blue}0.7211} & {\color{red}0.7499} \\
& LIQE~{\color{red}$\uparrow$}         & 3.7631 & 4.0856 & 4.2722 & {\color{blue}4.4863} & 4.3523 & 4.4046 & 4.1534 & 4.4626 & {\color{red}4.7758} \\ \hline

\multirow{10}{*}{DIV2K-Val~\cite{DIV2K}}
& PSNR~{\color{red}$\uparrow$}         & {\color{red}23.92} & 23.47 & 23.58 & 22.12 & 23.46 & 23.47 & {\color{blue}23.69} & 21.57 & 21.15 \\
& SSIM~{\color{red}$\uparrow$}         & {\color{blue}0.6435} & 0.6266 & 0.6425 & 0.5988 & 0.6419 & {\color{red}0.6609} & 0.6407 & 0.6051 & 0.5929 \\
& LPIPS~{\color{red}$\downarrow$}      & 0.2125 & 0.2175 & 0.2294 & 0.2477 & 0.2138 & 0.2253 & {\color{blue}0.2109} & 0.2451 & {\color{red}0.2087} \\
& DISTS~{\color{red}$\downarrow$}      & 0.1357 & 0.1262 & 0.1321 & 0.1286 & 0.1261 & {\color{red}0.1142} & 0.1274 & 0.1277 & {\color{blue}0.1232} \\
& MUSIQ~{\color{red}$\uparrow$}        & 73.49 & 74.05 & 74.33 & 73.75 & 74.37 & {\color{blue}75.37} & 74.10 & 73.54 & {\color{red}75.43} \\
& CLIPIQA+~{\color{red}$\uparrow$}     & 0.5820 & 0.6146 & 0.6248 & 0.6226 & {\color{blue}0.6342} & 0.6165 & 0.5847 & 0.5982 & {\color{red}0.7017} \\
& NIQE~{\color{red}$\downarrow$}       & {\color{red}2.9875} & 3.6177 & 3.5020 & {\color{blue}3.3029} & 3.5776 & 3.9560 & 4.0302 & 3.8030 & 3.7459 \\
& MANIQA~{\color{red}$\uparrow$}       & 0.4350 & 0.4417 & 0.4635 & 0.4935 & 0.4581 & 0.4626 & 0.4318 & {\color{blue}0.5000} & {\color{red}0.5639} \\
& MANIQA-PIPAL~{\color{red}$\uparrow$} & 0.6520 & 0.6730 & 0.6513 & 0.6575 & 0.6537 & {\color{blue}0.6743} & 0.6248 & 0.6285 & {\color{red}0.6791} \\
& LIQE~{\color{red}$\uparrow$}         & 4.5402 & 4.6016 & 4.7400 & 4.7524 & {\color{blue}4.8127} & 4.7458 & 4.5939 & 4.5119 & {\color{red}4.9218} \\

\bottomrule
\end{tabular}}
\label{tab:real_world_comp_supp}
\vspace{-7mm}
\end{table*}

\begin{figure*}[!t]
    \centering
    \footnotesize
    \setlength{\tabcolsep}{1.5pt}
    \renewcommand{\arraystretch}{0.95}

    \begin{tabular}{@{}cccc@{}}

        \includegraphics[width=0.243\linewidth]{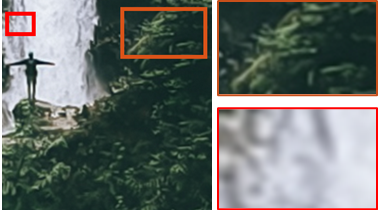}
        &
        \includegraphics[width=0.243\linewidth]{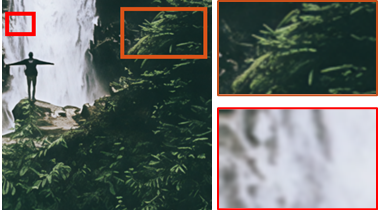}
        &
        \includegraphics[width=0.243\linewidth]{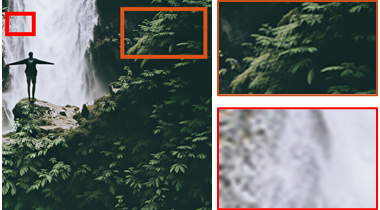}
        &
        \includegraphics[width=0.243\linewidth]{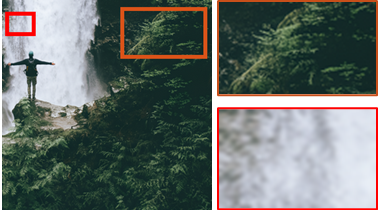}
        \\[-0.5mm]

        &
        26.69 / 0.7569
        &
        22.84 / 0.6348
        &
        \\[-0.5mm]

        (a) LQ patch from ScreenSR~\cite{vosr}
        & (b) ODTSR~\cite{ODTSR}
        & (c) Ours
        & (d) HQ patch
        \\[1.5mm]

        \includegraphics[width=0.243\linewidth]{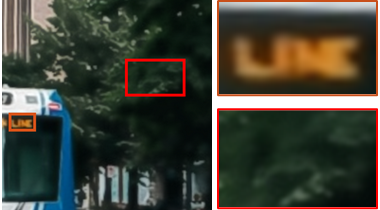}
        &
        \includegraphics[width=0.243\linewidth]{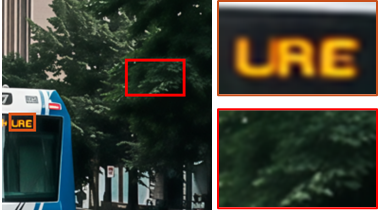}
        &
        \includegraphics[width=0.243\linewidth]{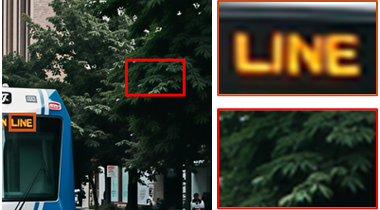}
        &
        \includegraphics[width=0.243\linewidth]{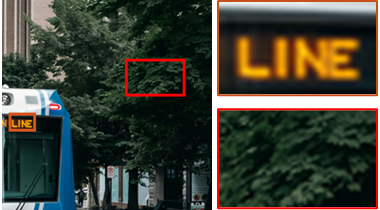}
        \\[-0.5mm]

        &
        25.11 / 0.7111
        &
        20.45 / 0.5674
        &
        \\[-0.5mm]

        (a) LQ patch from ScreenSR~\cite{vosr}
        & (b) ODTSR~\cite{ODTSR}
        & (c) Ours
        & (d) HQ patch
        \\[1.5mm]

        \includegraphics[width=0.243\linewidth]{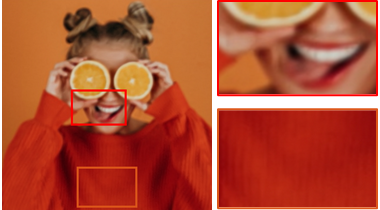}
        &
        \includegraphics[width=0.243\linewidth]{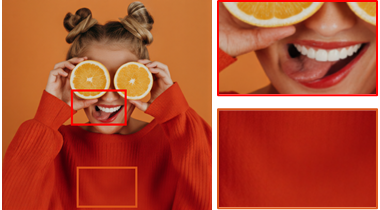}
        &
        \includegraphics[width=0.243\linewidth]{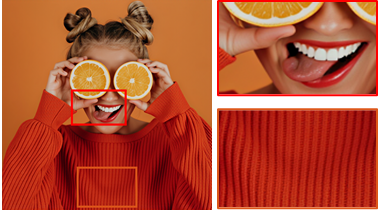}
        &
        \includegraphics[width=0.243\linewidth]{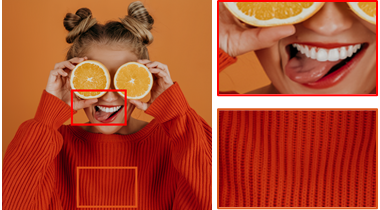}
        \\[-0.5mm]

        &
        28.84 / 0.7004
        &
        25.49 / 0.5996
        &
        \\[-0.5mm]

        (a) LQ patch from ScreenSR~\cite{vosr}
        & (b) ODTSR~\cite{ODTSR}
        & (c) Ours
        & (d) HQ patch
        \\[1.5mm]

        \includegraphics[width=0.243\linewidth]{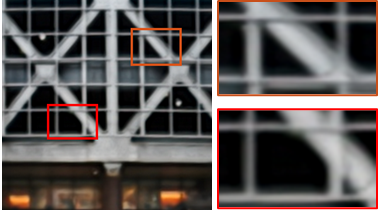}
        &
        \includegraphics[width=0.243\linewidth]{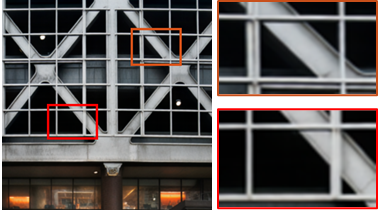}
        &
        \includegraphics[width=0.243\linewidth]{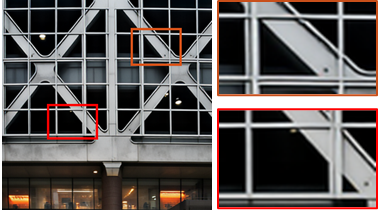}
        &
        \includegraphics[width=0.243\linewidth]{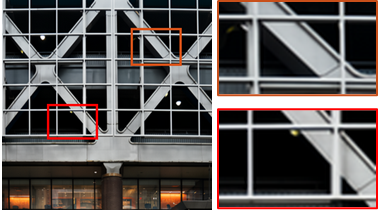}
        \\[-0.5mm]

        &
        23.21 / 0.8389
        &
        16.78 / 0.6564
        &
        \\[-0.5mm]

        (a) LQ patch from ScreenSR~\cite{vosr}
        & (b) ODTSR~\cite{ODTSR}
        & (c) Ours
        & (d) HQ patch
        \\

    \end{tabular}

    \vspace{-2mm}
    \caption{Visual comparison between ODTSR and our method on four examples.
    PSNR (dB)/SSIM values for the corresponding restored large patches are reported below.}
    \label{fig:supp_psnr_diff}
    \vspace{-3mm}
\end{figure*}

\clearpage

\begin{figure*}[!t]
\footnotesize
\centering
    \begin{tabular}{c c c c c c c}

            \multicolumn{3}{c}{\multirow{5}*[46.8pt]{
            \hspace{-2.5mm} \includegraphics[width=0.325\linewidth,height=0.235\linewidth]{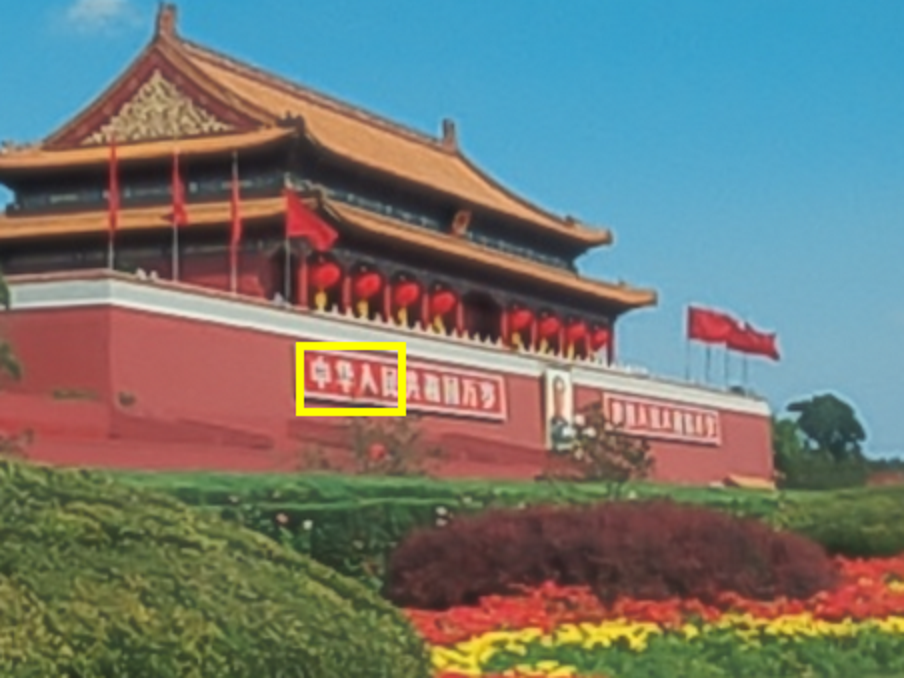}}}
            & \hspace{-4.0mm} \includegraphics[width=0.16\linewidth,height=0.105\linewidth]{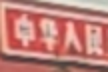}
            & \hspace{-4.0mm} \includegraphics[width=0.16\linewidth,height=0.105\linewidth]{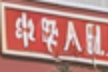} 
            & \hspace{-4.0mm} \includegraphics[width=0.16\linewidth,height=0.105\linewidth]{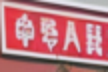} 
            & \hspace{-4.0mm} \includegraphics[width=0.16\linewidth,height=0.105\linewidth]{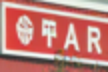} 
              \\
    		\multicolumn{3}{c}{~}                                   
            & \hspace{-4.0mm} (a) LQ patch 
            & \hspace{-4.0mm} (b) FaithDiff~\cite{FaithDiff}
            & \hspace{-4.0mm} (c) CODSR~\cite{CODSR}
            & \hspace{-4.0mm} (d) OMGSR~\cite{OMGSR} \\		
    	\multicolumn{3}{c}{~} 
            & \hspace{-4.0mm} \includegraphics[width=0.16\linewidth,height=0.105\linewidth]{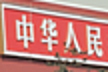} 
            & \hspace{-4.0mm} \includegraphics[width=0.16\linewidth,height=0.105\linewidth]{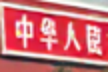} 
            & \hspace{-4.0mm} \includegraphics[width=0.16\linewidth,height=0.105\linewidth]{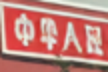} 
            & \hspace{-4.0mm} \includegraphics[width=0.16\linewidth,height=0.105\linewidth]{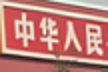} 
            \\
    	\multicolumn{3}{c}{\hspace{-4.0mm} LQ image from ScreenSR~\cite{vosr}}
            & \hspace{-4.0mm} (e) HQ patch
            & \hspace{-4.0mm} (f) StrSR~\cite{STRSR}
            & \hspace{-4.0mm} (g) TEASR~\cite{TeaSR}
            & \hspace{-4.0mm} (h) Ours \\

            \multicolumn{3}{c}{\multirow{5}*[46.8pt]{
            \hspace{-2.5mm} \includegraphics[width=0.325\linewidth,height=0.235\linewidth]{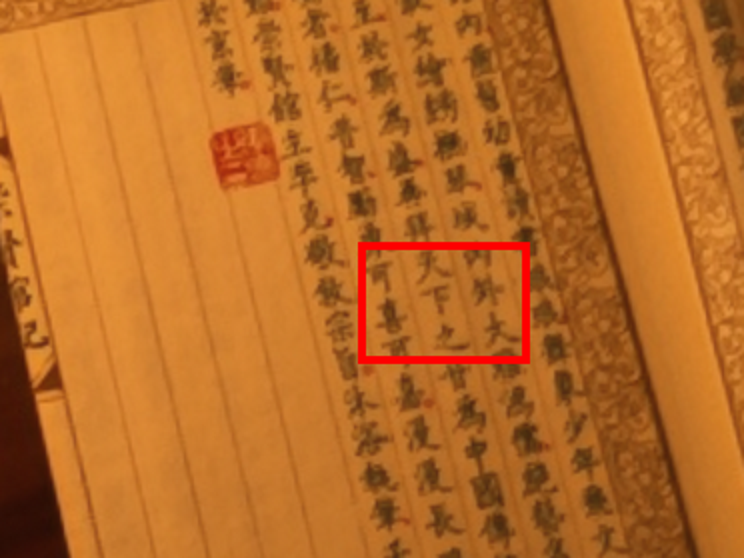}}}
            & \hspace{-4.0mm} \includegraphics[width=0.16\linewidth,height=0.105\linewidth]{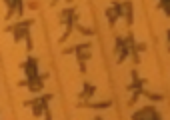}
            & \hspace{-4.0mm} \includegraphics[width=0.16\linewidth,height=0.105\linewidth]{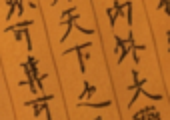} 
            & \hspace{-4.0mm} \includegraphics[width=0.16\linewidth,height=0.105\linewidth]{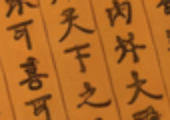} 
            & \hspace{-4.0mm} \includegraphics[width=0.16\linewidth,height=0.105\linewidth]{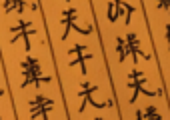} 
              \\
    		\multicolumn{3}{c}{~}                                   
            & \hspace{-4.0mm} (a) LQ patch 
            & \hspace{-4.0mm} (b) FaithDiff~\cite{FaithDiff}
            & \hspace{-4.0mm} (c) CODSR~\cite{CODSR}
            & \hspace{-4.0mm} (d) OMGSR~\cite{OMGSR} \\		
    	\multicolumn{3}{c}{~} 
            & \hspace{-4.0mm} \includegraphics[width=0.16\linewidth,height=0.105\linewidth]{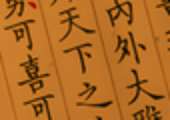} 
            & \hspace{-4.0mm} \includegraphics[width=0.16\linewidth,height=0.105\linewidth]{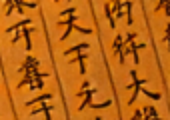} 
            & \hspace{-4.0mm} \includegraphics[width=0.16\linewidth,height=0.105\linewidth]{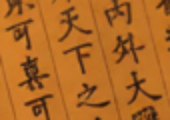} 
            & \hspace{-4.0mm} \includegraphics[width=0.16\linewidth,height=0.105\linewidth]{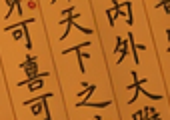} 
            \\
    	\multicolumn{3}{c}{\hspace{-4.0mm} LQ image from ScreenSR~\cite{vosr} }
            & \hspace{-4.0mm} (e) HQ patch
            & \hspace{-4.0mm} (f) StrSR~\cite{STRSR}
            & \hspace{-4.0mm} (g) TEASR~\cite{TeaSR}
            & \hspace{-4.0mm} (h) Ours \\

            \multicolumn{3}{c}{\multirow{5}*[46.8pt]{
            \hspace{-2.5mm} \includegraphics[width=0.325\linewidth,height=0.235\linewidth]{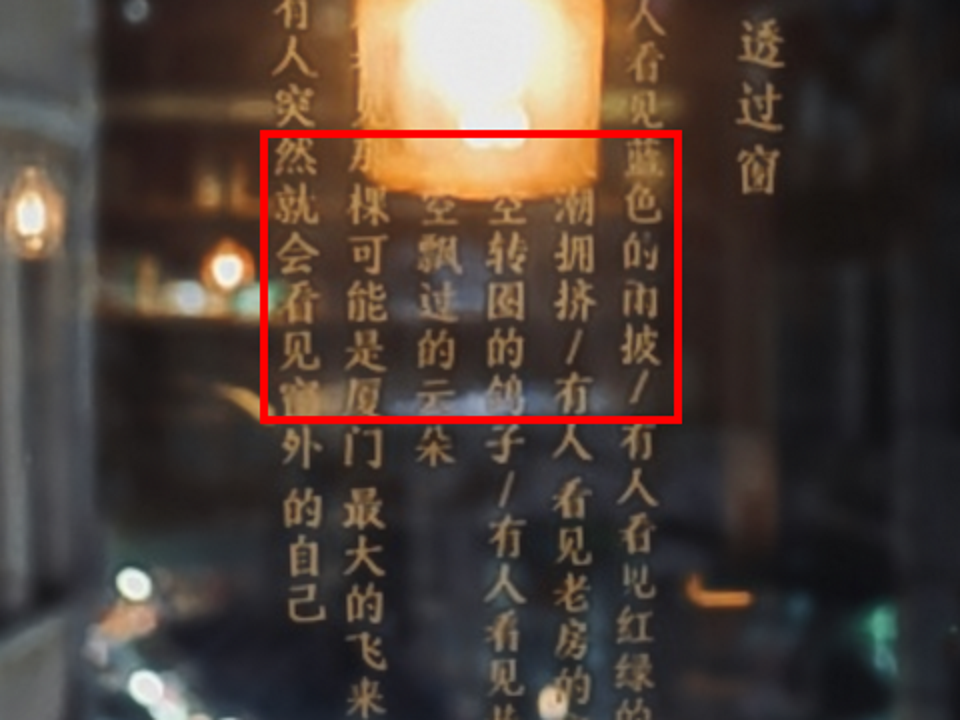}}}
            & \hspace{-4.0mm} \includegraphics[width=0.16\linewidth,height=0.105\linewidth]{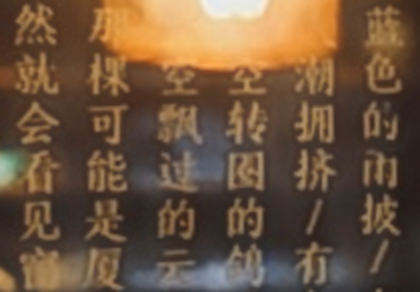}
            & \hspace{-4.0mm} \includegraphics[width=0.16\linewidth,height=0.105\linewidth]{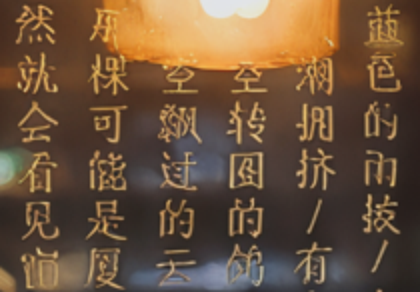} 
            & \hspace{-4.0mm} \includegraphics[width=0.16\linewidth,height=0.105\linewidth]{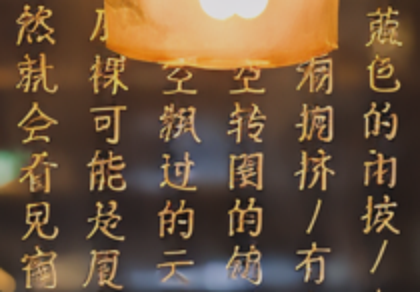} 
            & \hspace{-4.0mm} \includegraphics[width=0.16\linewidth,height=0.105\linewidth]{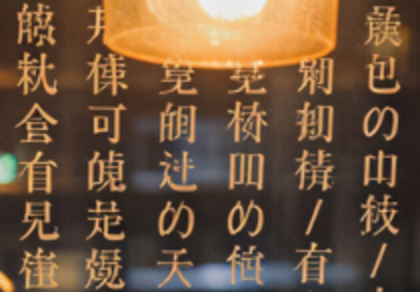} 
              \\
    		\multicolumn{3}{c}{~}                                   
            & \hspace{-4.0mm} (a) LQ patch 
            & \hspace{-4.0mm} (b) FaithDiff~\cite{FaithDiff}
            & \hspace{-4.0mm} (c) CODSR~\cite{CODSR}
            & \hspace{-4.0mm} (d) OMGSR~\cite{OMGSR} \\		
    	\multicolumn{3}{c}{~} 
            & \hspace{-4.0mm} \includegraphics[width=0.16\linewidth,height=0.105\linewidth]{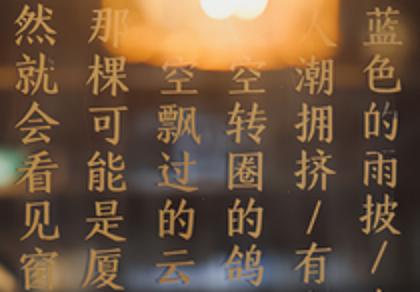} 
            & \hspace{-4.0mm} \includegraphics[width=0.16\linewidth,height=0.105\linewidth]{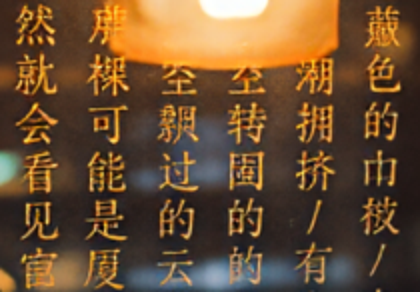} 
            & \hspace{-4.0mm} \includegraphics[width=0.16\linewidth,height=0.105\linewidth]{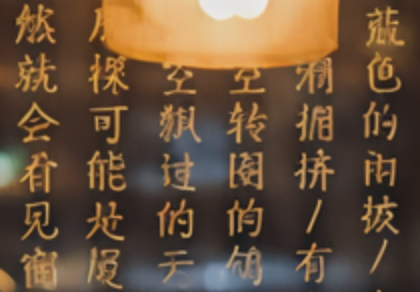} 
            & \hspace{-4.0mm} \includegraphics[width=0.16\linewidth,height=0.105\linewidth]{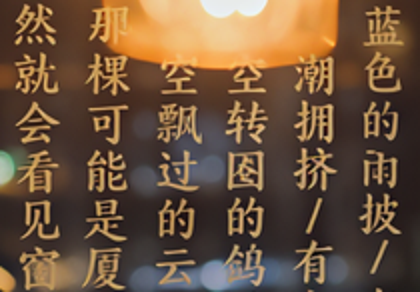} 
            \\
    	\multicolumn{3}{c}{\hspace{-4.0mm} LQ image from ScreenSR~\cite{vosr} }
            & \hspace{-4.0mm} (e) HQ patch
            & \hspace{-4.0mm} (f) StrSR~\cite{STRSR}
            & \hspace{-4.0mm} (g) GDPO-SR~\cite{gdposr}
            & \hspace{-4.0mm} (h) Ours \\

            \multicolumn{3}{c}{\multirow{5}*[45.6pt]{
            \hspace{-2.5mm} \includegraphics[width=0.325\linewidth,height=0.235\linewidth]{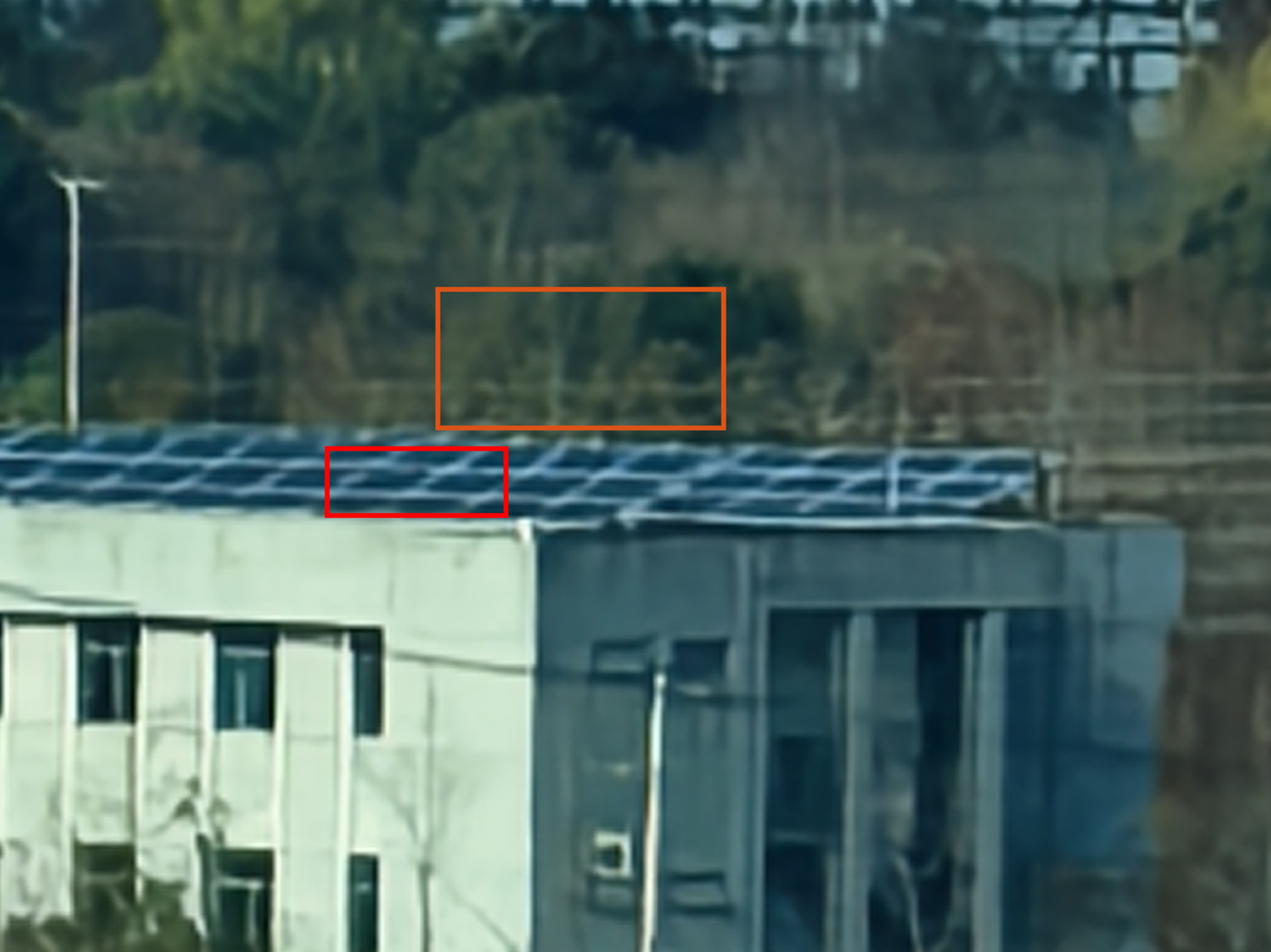}}}
            & \hspace{-4.0mm} \includegraphics[width=0.16\linewidth,height=0.105\linewidth]{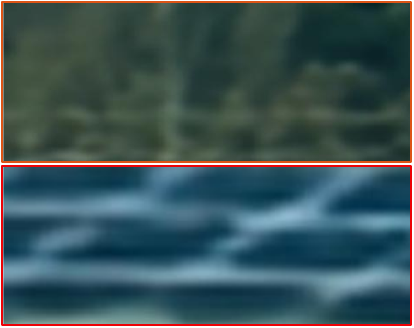}
            & \hspace{-4.0mm} \includegraphics[width=0.16\linewidth,height=0.105\linewidth]{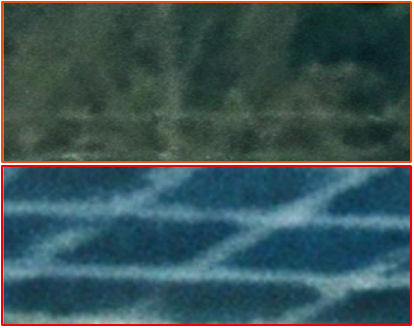} 
            & \hspace{-4.0mm} \includegraphics[width=0.16\linewidth,height=0.105\linewidth]{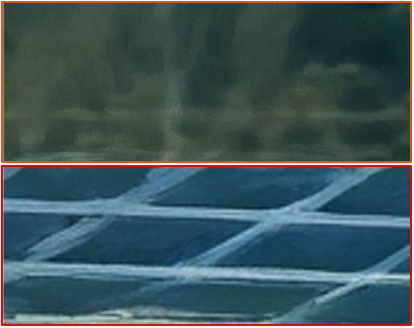} 
            & \hspace{-4.0mm} \includegraphics[width=0.16\linewidth,height=0.105\linewidth]{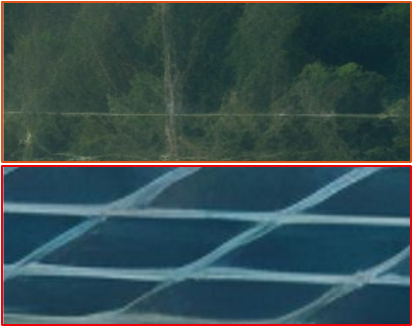} 
              \\
    		\multicolumn{3}{c}{~}                                   
            & \hspace{-4.0mm} (a) LQ patch 
            & \hspace{-4.0mm} (b) SUPIR~\cite{SUPIR}
            & \hspace{-4.0mm} (c) FaithDiff~\cite{FaithDiff}
            & \hspace{-4.0mm} (d) GDPO-SR~\cite{gdposr} \\		
    	\multicolumn{3}{c}{~} 
            & \hspace{-4.0mm} \includegraphics[width=0.16\linewidth,height=0.105\linewidth]{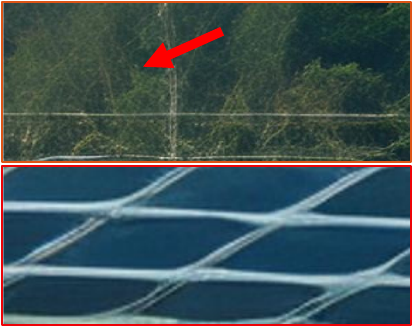} 
            & \hspace{-4.0mm} \includegraphics[width=0.16\linewidth,height=0.105\linewidth]{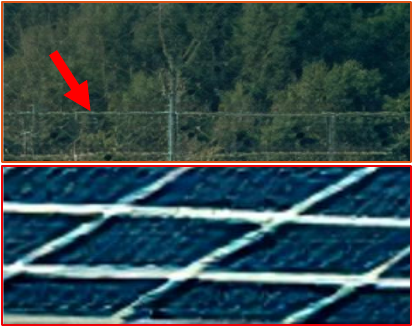} 
            & \hspace{-4.0mm} \includegraphics[width=0.16\linewidth,height=0.105\linewidth]{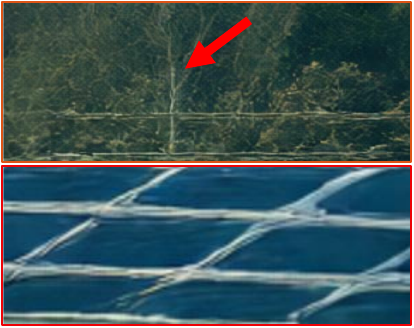} 
            & \hspace{-4.0mm} \includegraphics[width=0.16\linewidth,height=0.105\linewidth]{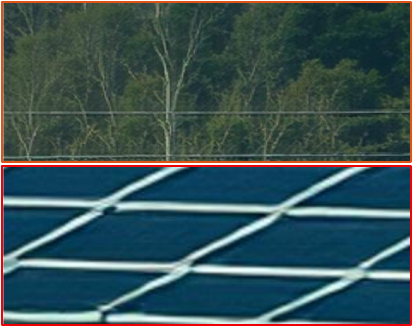} 
            \\
    	\multicolumn{3}{c}{\hspace{-4.0mm} LQ image from HW\_Track2~\cite{HWTrack2}}
            & \hspace{-4.0mm} (e) CODSR~\cite{CODSR}
            & \hspace{-4.0mm} (f) StrSR~\cite{STRSR}
            & \hspace{-4.0mm} (g) TEASR~\cite{TeaSR}
            & \hspace{-4.0mm} (h) Ours \\

            \multicolumn{3}{c}{\multirow{5}*[45.6pt]{
            \hspace{-2.5mm} \includegraphics[width=0.325\linewidth,height=0.235\linewidth]{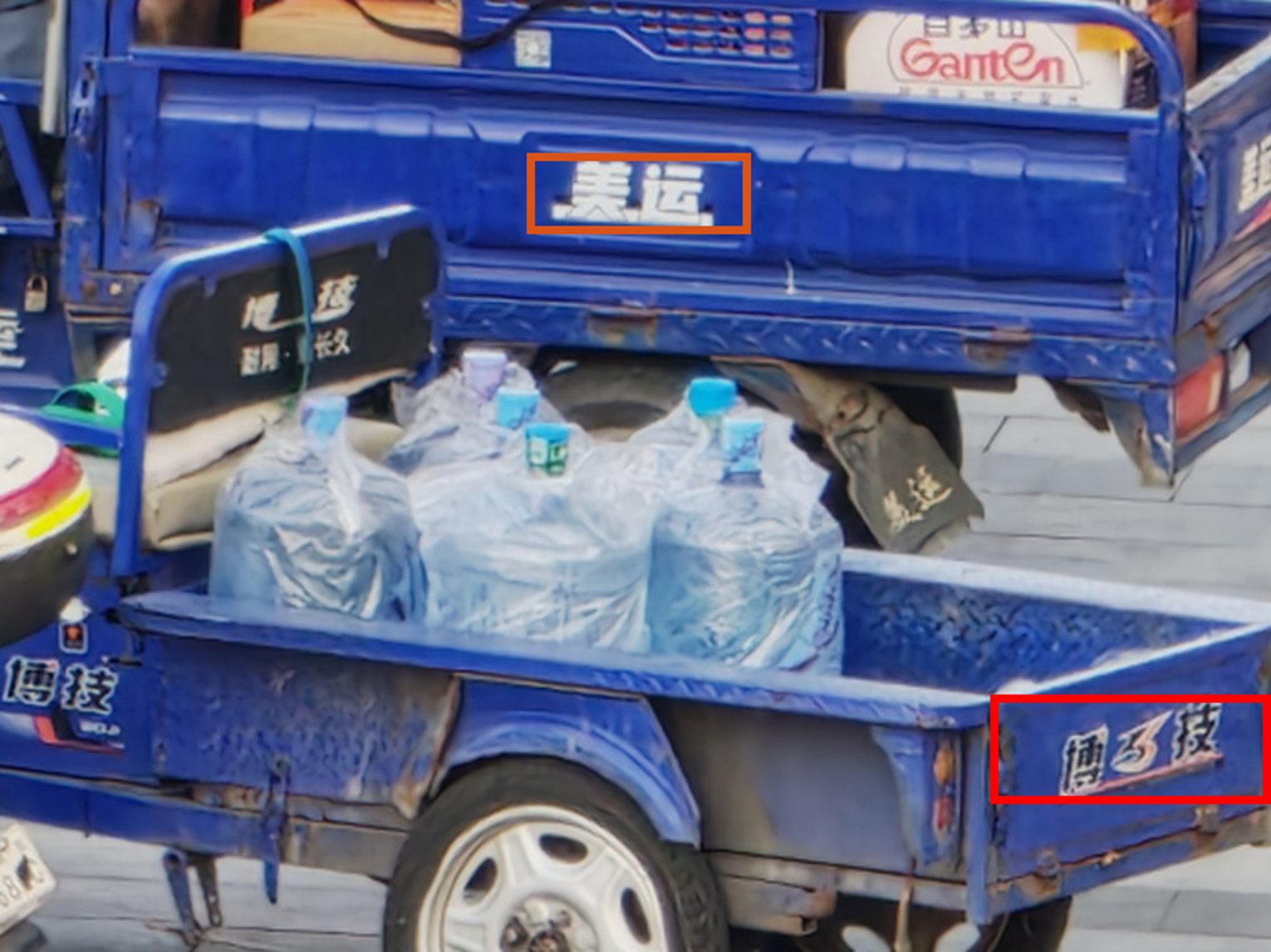}}}
            & \hspace{-4.0mm} \includegraphics[width=0.16\linewidth,height=0.105\linewidth]{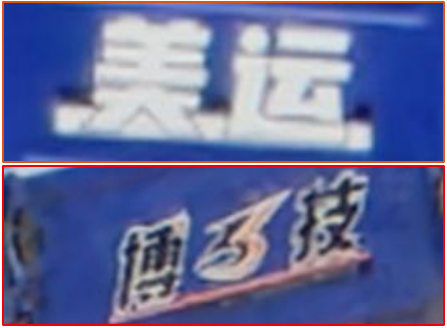}
            & \hspace{-4.0mm} \includegraphics[width=0.16\linewidth,height=0.105\linewidth]{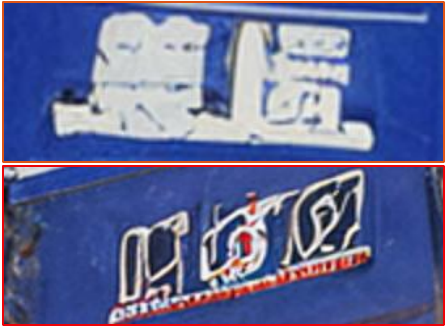} 
            & \hspace{-4.0mm} \includegraphics[width=0.16\linewidth,height=0.105\linewidth]{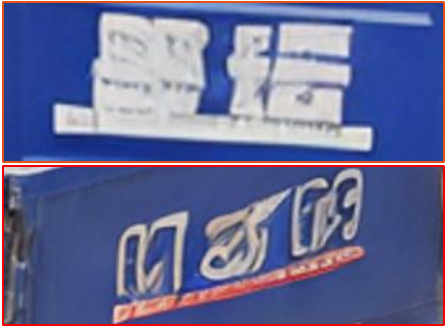} 
            & \hspace{-4.0mm} \includegraphics[width=0.16\linewidth,height=0.105\linewidth]{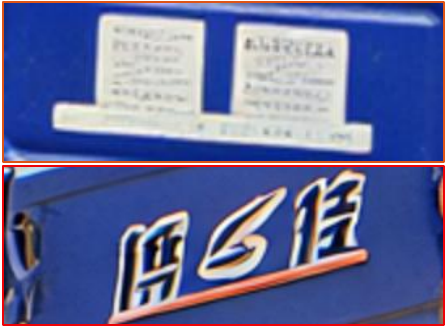} 
              \\
    		\multicolumn{3}{c}{~}                                   
            & \hspace{-4.0mm} (a) LQ patch 
            & \hspace{-4.0mm} (b) FaithDiff~\cite{FaithDiff}
            & \hspace{-4.0mm} (c) GDPO-SR~\cite{gdposr}
            & \hspace{-4.0mm} (d) OMGSR~\cite{OMGSR} \\		
    	\multicolumn{3}{c}{~} 
            & \hspace{-4.0mm} \includegraphics[width=0.16\linewidth,height=0.105\linewidth]{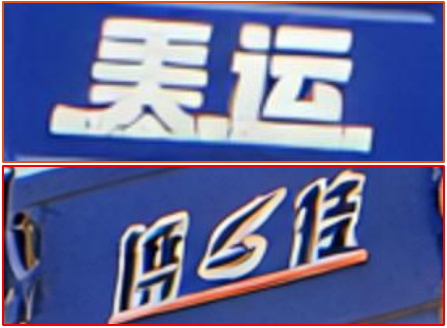} 
            & \hspace{-4.0mm} \includegraphics[width=0.16\linewidth,height=0.105\linewidth]{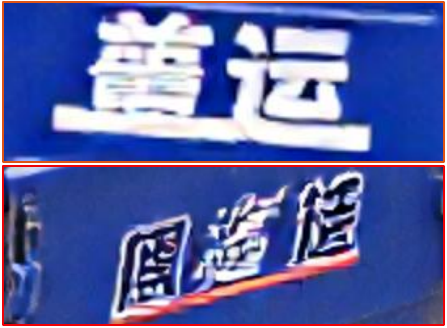} 
            & \hspace{-4.0mm} \includegraphics[width=0.16\linewidth,height=0.105\linewidth]{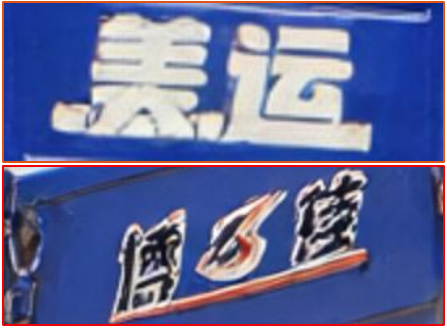} 
            & \hspace{-4.0mm} \includegraphics[width=0.16\linewidth,height=0.105\linewidth]{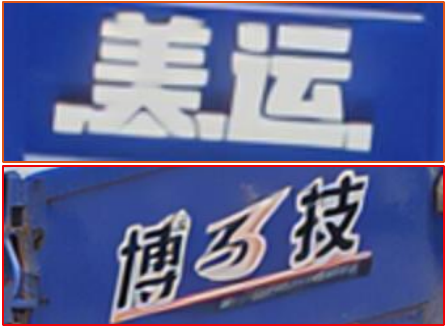} 
            \\
    	\multicolumn{3}{c}{\hspace{-4.0mm} LQ image captured with an OPPO Find X9 Ultra }
            & \hspace{-4.0mm} (e) ODTSR~\cite{ODTSR}
            & \hspace{-4.0mm} (f) StrSR~\cite{STRSR}
            & \hspace{-4.0mm} (g) TEASR~\cite{TeaSR}
            & \hspace{-4.0mm} (h) Ours \\

    \end{tabular}
\vspace{-4mm}
\caption{Image SR results on real-world benchmarks. Without using textual prompts, our method restores character shapes and fine geometric structures more faithfully than competing methods, with fewer visual artifacts.}
\label{fig: supp_vis_real_comp}
\vspace{-7mm}
\end{figure*}



\restoregeometry
\end{document}